\documentclass[letterpaper]{article} \usepackage[preprint]{aaai2027}  \usepackage[hyphens]{url}  \usepackage{graphicx}    \usepackage{natbib}  \usepackage{caption} 
\usepackage{amsmath}
\usepackage{amssymb}
\usepackage{booktabs}
\usepackage{multirow}
\usepackage{tcolorbox}
\usepackage{xcolor}
\usepackage{colortbl}
\usepackage{textcomp}
\usepackage{listings}

\DeclareCaptionStyle{ruled}{labelfont=normalfont,labelsep=colon,strut=off} \title{WebLinker: State-Transition Graph Guided Trajectory Synthesis for Autonomous Web Agents}
\author{
Maosheng Qin\textsuperscript{1,2},
Xinyu Hu\textsuperscript{1,2},
Jinglei Chen\textsuperscript{3}\footnotemark[1],
Jiexiang Wang\textsuperscript{3},
Sheng Guo\textsuperscript{3},
Haobo Wang\textsuperscript{1,2}\thanks{Corresponding authors: Haobo Wang and Jinglei Chen.}
}
\affiliations{
\textsuperscript{1}State Key Laboratory of Blockchain and Data Security, Zhejiang University\\
\textsuperscript{2}Innovation and Management Center, School of Software Technology(Ningbo), Zhejiang University\\
\textsuperscript{3}Ant Group\\
\texttt{\{qinmaosheng,wanghaobo\}@zju.edu.cn},
\texttt{chenjinglei.cjl@mybank.cn}
}

\begin{document}
\maketitle
\begin{abstract}
Large Language Models (LLMs) have advanced the capabilities of Web Agents to handle complex tasks. However, acquiring high-quality scalable trajectory data remains a critical bottleneck for training these agents in dynamic web environments. Conventional human annotation is resource-intensive and inconsistent, while existing synthetic approaches suffer from task hallucination and noisy, stuck trajectories. To address these challenges, we propose \textbf{WebLinker}, a framework mirroring the human cognitive process of \textit{Discovery, Trial-and-Error, and Mastery}. 
Specifically, (1) we first construct a skeletal State-Transition Graph by exploring the website to \textit{discover} its main structure. (2) An experience-augmented loop is then employed to densify the graph through iterative \textit{trial-and-error}.
 (3) To \textit{master} web tasks, a Semantic Walker navigates the graph to sample long-horizon, complex trajectories.
By generating instructions from observed interactions, WebLinker delivers highly executable supervision while substantially reducing task hallucination and trajectory noise.
Strong empirical results on the WebArena and Mind2Web benchmarks demonstrate the importance of executability and logical coherence in synthetic supervision. 
The code is released at \url{https://github.com/QMMMS/WebLinker}.

\end{abstract}

\section{Introduction}

Automated agents powered by Large Language Models (LLMs) have demonstrated remarkable potential in autonomously completing complex web tasks~\cite{fang-etal-2025-webevolver, DBLP:journals/corr/abs-2504-00906, DBLP:journals/corr/abs-2509-13305, DBLP:conf/iclr/00030CFCKR25}. 
Achieving high-level autonomy depends on three core capabilities: accurate intent understanding, strategic long-horizon planning, and precise action execution. 
Consequently, the development of robust web agents is critically dependent on the availability of high-quality, multi-step interaction trajectories that can serve as effective training supervision~\cite{sun-etal-2025-os, DBLP:journals/corr/abs-2511-06101, DBLP:conf/iclr/ZhengWW024}.

\begin{figure}[t]
\centering
  \includegraphics[width=0.92\columnwidth]{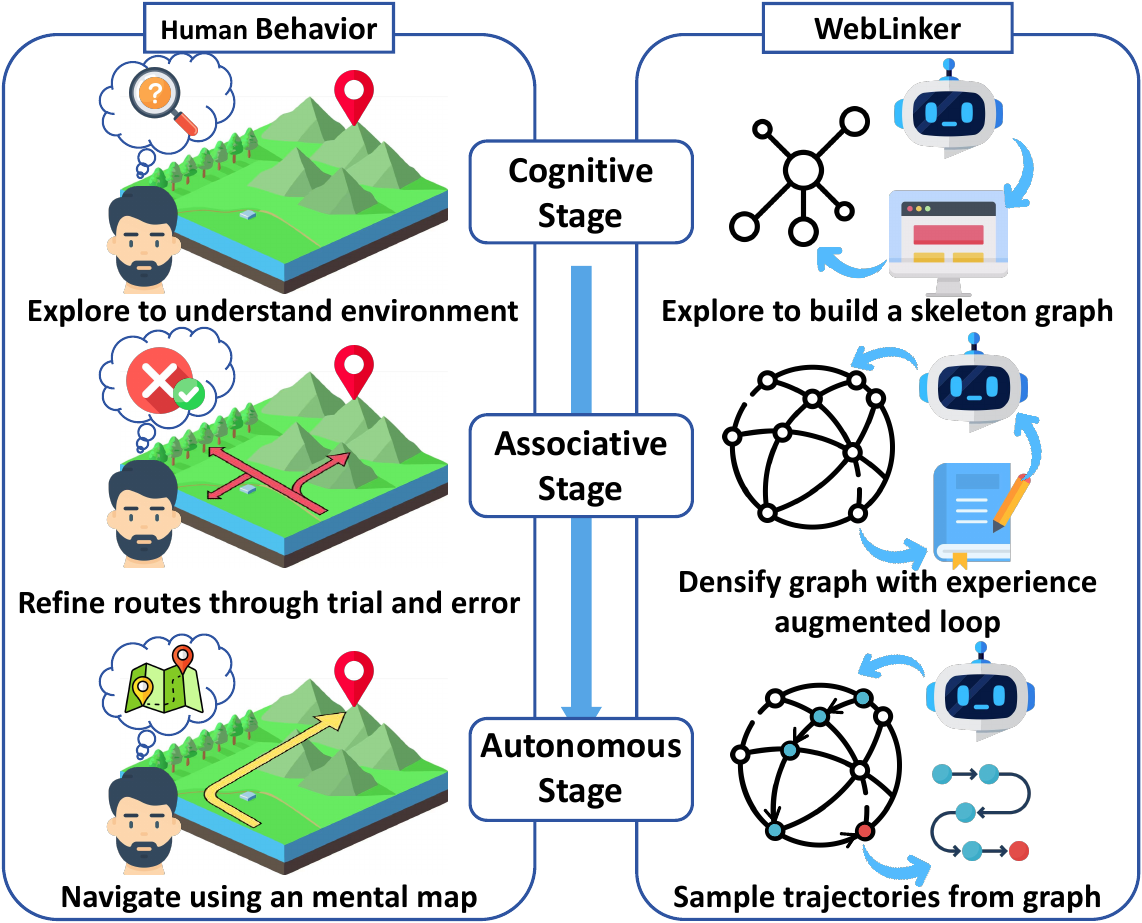}
  \caption{The motivation of {WebLinker}. As humans master unfamiliar environment from exploration, trial-and-error to map-based navigation, our framework mirrors this cognitive process by progressively constructs and densifies a State-Transition Graph, utilizing it as a structured memory to sample trajectories.}
  \label{fig:insight}
\end{figure}

However, acquiring large-scale, high-quality web trajectories remains a persistent bottleneck. 
Manual collection is inherently labor-intensive, costly, and difficult to scale due to the dynamic and diverse web interfaces~\cite{DBLP:journals/tmlr/GuZNZGXCSXQSS25, DBLP:journals/corr/abs-2501-12326, DBLP:conf/nips/LiBLRCTR24}. 
Recent research has shifted towards synthetic data generation and also faces fundamental limitations: 
(1) \textbf{Existing graph-based modeling} predominantly treats UI state graphs merely as online execution tools or offline retrieval aids~\cite{wu-etal-2024-mobilevlm, guan-etal-2025-kg}. However, this under-exploits their potential as highly structured, generative resources for data synthesis. Furthermore, the construction of these graphs often relies on naive exploration strategies (e.g., random walk or automated scripts)~\cite{DBLP:journals/corr/abs-2509-15738, DBLP:conf/cvpr/SunZYWVXLZ25}, failing to capture the semantic coherence and logical workflow characteristic of authentic human-computer interaction.
(2) \textbf{Task-Driven Synthesis} struggles with scalability and data diversity. In contrast, self-synthesis methods suffer from task hallucination and trajectory noise, as they frequently generate unfulfillable goals from static observations or produce wandering paths that require extensive post-repair~\cite{DBLP:conf/icml/MurtyMSJL24, DBLP:journals/corr/abs-2511-06101, pahuja-etal-2025-explorer}.

\begin{table}[t]
\centering
\footnotesize
\setlength{\tabcolsep}{3pt}
\resizebox{\columnwidth}{!}{\begin{tabular}{llll}
\toprule
\textbf{Method} & \textbf{Graph} & \textbf{Graph Role} & \textbf{Order} \\
\midrule
AgentTrek & -- & N/A & Tutorial $\rightarrow$ Replay \\
OS-Genesis & -- & N/A & Step Interaction $\rightarrow$ Task $\rightarrow$ Trajectory \\
SynthAgent & -- & N/A & Task $\rightarrow$ Execution/Refinement \\
Go-Browse & URL Graph & Frontier Search & URL Frontier $\rightarrow$ Task $\rightarrow$ Trajectory \\
KG-RAG & UTG-derived KG & Retrieval/Planning & Given Task $\rightarrow$ Retrieved Path \\
WebLinker & State-Transition Graph & Supervision Source & Trajectory $\rightarrow$ Graph $\rightarrow$ Task \\
\bottomrule
\end{tabular}
}
\caption{Comparison of WebLinker with representative synthetic-data and graph-based GUI/Web agent methods.}
\label{tab:method_distinction}
\end{table}

To address these limitations, we draw inspiration from \textit{Fitts and Posner's Three Stages of Learning}~\cite{fitts1967human}. As illustrated in Figure~\ref{fig:insight}, human users adapt new web environments from understanding the layout (\textit{Cognitive Stage}), to refining interactions through trial-and-error (\textit{Associative Stage}) and finally internalizing an interconnected network of web pathways to execute complex tasks efficiently (\textit{Autonomous Stage}). 
Motivated by the insight that State-Transition Graph is an ideal computational equivalent of human cognitive map, we propose \textbf{WebLinker}, which mimics this learning curve to synthesize training data via three progressive phases:
(1) \textbf{Structural Graph Discovery}: The agent first performs broad exploration to rapidly map the website's backbone structure and layout.
(2) \textbf{Functional Graph Densification}: Corresponding to the associative stage, we employ an experience-augmented Planner-Actor-Judger loop to uncover core functionalities, densifying the graph with semantic intents and executable actions.
(3) \textbf{Semantic Walking and Synthesis}: Instead of random sampling, a Walker traverses the graph and generates long-horizon, coherent trajectories. 
Finally, we perform reverse synthesis to derive the corresponding Instructions, Answers and Reasoning. 
By generating tasks only \textit{after} a valid trajectory is established, WebLinker delivers highly executable, coherent trajectories with substantially reduced task hallucination and noise.

Empirical evaluations on the WebArena~\cite{DBLP:conf/iclr/ZhouX0ZLSCOBF0N24} and Mind2Web~\cite{DBLP:conf/nips/DengGZCSWSS23} benchmarks demonstrate the efficacy of WebLinker. 
Our method outperforms strong baselines, elevates the success rate from 23.45\% to 30.53\% on WebArena, establishing WebLinker as an efficient and scalable synthesis solution across environments.

\begin{figure*}[t]
\centering
  \includegraphics[width=2\columnwidth]{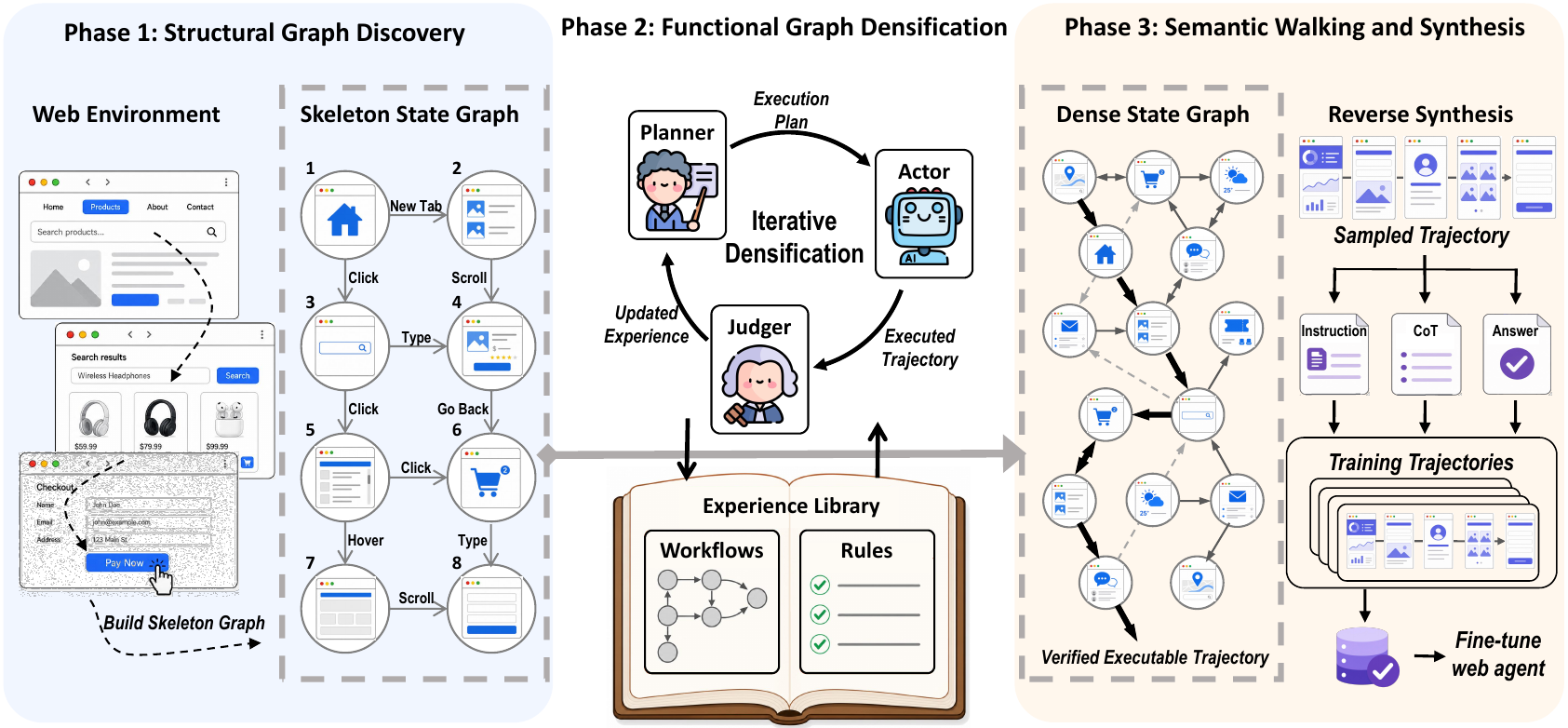}
\caption{Pipeline of WebLinker. \textbf{Phase 1.} Guided by diverse topics, the Explorer agent performs structural discovery to map the website and construct a sparse State-Transition Graph. \textbf{Phase 2.} An experience-augmented Planner-Actor-Judger loop densifies the graph by uncovering executable actions and functional transitions. \textbf{Phase 3.} A Walker samples executable trajectories from the graph, and a Synthesizer generates the corresponding instructions and CoT reasoning, yielding high-quality training data.}
  \label{fig:method}
\end{figure*}

\section{Related Works}

\subsection{GUI and Web Agents}
The field of GUI automation has rapidly evolved from heuristic scripts to autonomous agents powered by Large Language Models (LLMs)~\citep{wei-etal-2025-webagent, DBLP:journals/corr/abs-2511-12997, DBLP:journals/corr/abs-2503-22673}. 
Early research focused on prompting mechanisms, such as ReAct~\citep{DBLP:conf/iclr/YaoZYDSN023} and tool-use frameworks~\citep{DBLP:journals/corr/abs-2308-08155}, or integrating world models for environment interaction~\citep{DBLP:conf/nips/XieZCLZCHCSLLXZ24}. 
Recently, the frontier has shifted towards end-to-end architectures like UI-TARS~\citep{DBLP:journals/corr/abs-2501-12326}. These systems unify perception and action, operating directly on raw screenshots to achieve robust generalization across diverse web and mobile platforms.

Several works have explored \textbf{graph-based modeling} to construct the state space.MobileVLM~\citep{wu-etal-2024-mobilevlm} and AppAgent~\citep{DBLP:conf/chi/ZhangYLLHCHF025} utilize random walk algorithms to map applications, representing UI pages as nodes and actions as edges. 
AutoDroid~\citep{DBLP:conf/mobicom/0004LLZYLJLZL24} and KG-RAG~\citep{guan-etal-2025-kg} leverage UI Transition Graphs (UTGs) for offline planning and knowledge retrieval, while Go-Browse~\citep{gandhi2026gobrowse} uses graphs for URL-level frontier management in WebArena trajectory collection. 
However, many methods use naive exploration (e.g., DroidBot~\citep{DBLP:conf/icse/LiYGC17}) that lacks human semantic coherence~\citep{DBLP:conf/cvpr/SunZYWVXLZ25}. Moreover, they treat graphs merely as online execution tools rather than generative resources for trajectory synthesis.

\subsection{Trajectory Synthesis for Agents}

Training effective GUI agents requires large-scale, diverse task trajectories. Early datasets, such as Mind2Web~\citep{DBLP:conf/nips/DengGZCSWSS23} and AndroidControl~\citep{DBLP:conf/nips/LiBLRCTR24}, were constructed through human demonstrations. To overcome the high collection costs and labor intensity of human-annotated data, recent research has shifted towards automated data generation~\citep{DBLP:conf/iclr/ChenH0TZZHBGCLW25, DBLP:journals/corr/abs-2505-20013}. AgentTrek~\citep{DBLP:conf/iclr/XuLSWWMX025} and TongUI~\citep{zhang2025tongui} scale trajectory generation by scraping and converting web tutorials into structured workflows. Other methods leverage environment modeling~\citep{DBLP:journals/corr/abs-2507-04370} or focus on autonomous skill discovery~\citep{DBLP:journals/corr/abs-2505-20013}.

Despite expanded data scale, generating executable and coherent tasks remains challenging. 
OS-Genesis~\citep{sun-etal-2025-os} pioneered reverse task synthesis through random GUI exploration, but suffers from single-step hallucinations.
Explorer~\citep{pahuja-etal-2025-explorer} refines initial tasks during execution, but trajectory noise is relatively large due to drift and endless refinement.
SynthAgent~\citep{DBLP:journals/corr/abs-2511-06101} introduces dual refinement of tasks and trajectories to mitigate hallucinations and noise.
Table~\ref{tab:method_distinction} summarizes the key distinction. While prior methods use graphs mainly for retrieval or exploration-frontier management, WebLinker treats the State-Transition Graph as the \textbf{source of supervision}: it synthesizes tasks only \textbf{after} a valid trajectory is established, grounding goals and reasoning in accumulated interaction knowledge to deliver highly executable, coherent supervision.

\section{Method}

\paragraph{Problem Formulation}
We formulate the web automation task as a Partially Observable Markov Decision Process (POMDP), defined by the tuple $\mathcal{M} = (\mathcal{S}, \mathcal{A}, \mathcal{O}, \mathcal{T}, \mathcal{R}, \mathcal{Q})$.
The agent processes a user query $q \in \mathcal{Q}$.
At each time step $t$, the agent receives an observation $o_t \in \mathcal{O}$ and makes an action $a_t \in \mathcal{A}$ conditioned on the cumulative interaction history $h_t = (o_0, a_0, \dots, o_t)$. 
The objective of our framework is to autonomously synthesize a dataset $\mathcal{D}_{syn} = \{(\hat{q}_i, \hat{\tau}_i)\}_{i=1}^N$, where $\hat{q}$ denotes the synthesized query and $\hat{\tau}$ denotes the corresponding verified trajectory.
The synthetic dataset is used to train an agent policy $\pi$ to approximate the optimal policy $\pi^*$ that maximizes the expected task success rate on real-world queries:
\begin{equation}
    \pi^* = \underset{\pi}{\arg\max} \mathbb{E}_{q \sim \mathcal{Q}} \left[ \mathbb{E}_{\tau \sim \pi(\cdot|q)} \left[ \mathcal{R}(\tau) \right] \right]
    \label{eq:objective}
\end{equation}
where $\mathcal{R}(\tau) \in \{0, 1\}$ is a reward function that indicates whether trajectory $\tau$ satisfies the query $q$.

As an intuitive analogy, human users typically adapt new web environment through a progressive learning process: they first understand the interface layout, then explore functional interactions, and finally internalize efficient navigation paths. 
Inspired by this learning pattern, we organize WebLinker into three progressive phases that gradually construct and exploit a State-Transition Graph of the website for trajectory synthesis.

\subsection{Structural Graph Discovery}

In \textit{Cognitive Stage}, human users navigate unfamiliar websites through a cognitive process of \textit{Discovery}, where the interface structure is first understood before performing specific tasks. 
The first phase of WebLinker rapidly explores the website to construct a skeletal State-Transition Graph, establishing the \textbf{structural backbone} for subsequent functional exploration and trajectory synthesis.

\paragraph{Exploration and Annotation}
To ensure broad coverage, we initially generate a set of diverse topics $\mathcal{T}_{topics}$ based on the website's meta-data. 
For each episode, the \textbf{Explorer Agent} is conditioned on a specific topic $T \in \mathcal{T}_{topics}$ (e.g., generate sales report). 
At time step $t$, unlike random probing, the agent prioritizes navigational components relevant to $T$, sampling an action $a_t$ based on the current observation $o_t$ and history $h_t$:
\begin{equation}
    a_t \sim \pi_{\text{explorer}}(a_t \mid o_t, h_t, T)
\end{equation}
Subsequently, to capture the precise semantics of the transition, a retrospective \textbf{Observer Agent} analyzes the execution tuple $(o_t, a_t, o_{t+1})$. 
It synthesizes a verified local intent $I_t$ (e.g., submit post) and a concise state summary $S$, ensuring that the description is grounded in the actual state change rather than hypotheses. This provides reliable semantic labels for subsequent graph construction:
\begin{equation}
    (I_t,S_{t}, S_{t+1}) \leftarrow \text{Observer}(o_t, a_t, o_{t+1})
\end{equation}

\paragraph{Graph Construction}
The exploration process incrementally constructs the State-Transition Graph: $\mathcal{G} = (\mathcal{V}, \mathcal{E})$.
Each node $v \in \mathcal{V}$ abstracts a unique webpage state, represented as a tuple containing the Accessibility Tree, the URL, and the semantic summary $S$ generated by the Observer.
Correspondingly, each directed edge $e \in \mathcal{E}$ represents a transition $(v_i, v_j, a, I)$, explicitly labeled with the executed action $a$ and the synthesized intent $I$.

To maintain graph compactness despite dynamic web content, we employ a structural similarity mechanism for state merging.
For each new observation, we retrieve the top-$k$ existing candidates via BM25~\citep{DBLP:journals/ftir/RobertsonZ09} and compute the difference in accessibility nodes.
States are considered equivalent and merged if the element difference $\Delta_{elem}$ is below the threshold; otherwise, a new node is instantiated.
This mechanism effectively prunes redundancy, transforming linear exploration traces into a connected, cyclic graph.

\subsection{Functional Graph Densification}

In \textit{Associative Stage}, learners optimize behavior through \textit{trial and error}. 
We introduce a Planner-Actor-Judger loop to transform the skeletal graph into a \textbf{functionally enriched structure} by uncovering executable actions and their semantic purposes, thereby providing a richer set of pathways for subsequent trajectory synthesis.

\paragraph{Intent Proposal}
To expand the functional coverage of the current graph $\mathcal{G}$, we sample a frontier node $v_{seed}$ to serve as a springboard  (e.g., code repository settings page), and an LLM generates a high-level meta intent $I_{meta}$ based on it. 
Notably, $v_{seed}$ serves as a reference context rather than a restrictive terminal goal, encouraging the agent to explore beyond the current known states.

\paragraph{Planner-Actor-Judger Loop}
We employ an iterative loop to ground abstract intent into executable actions and accumulated experience. 
The process begins with the \textbf{Planner Agent}, which retrieves context $\mathcal{C}$ consisting of: 
(1) $\mathcal{C}_{graph}$: existing navigation paths in $\mathcal{G}$ leading to $v_{seed}$; and 
(2) $\mathcal{C}_{exp}$: relevant workflows and heuristics retrieved from an evolving Experience Library $\mathcal{L}=(\mathcal{W},\mathcal{H})$, where $\mathcal{W}$ stores successful workflows (e.g., reusable form-filling steps) and $\mathcal{H}$ stores heuristic rules derived from past trials (e.g., reminder of required fields). 
The Planner synthesizes a step-by-step plan $P$, rectifying hallucinations or infeasible sub-goals by grounding them in retrieved graph paths and prior experiences (a case study is provided in the Technical Supplement):
\begin{equation}
\begin{aligned}
&\mathcal{C}_{graph} \leftarrow \text{Search}_{\mathcal{G}}(\to v_{seed}, k) \\
&\mathcal{C}_{exp} \leftarrow \text{Retrieve}_{\mathcal{L}}(I_{meta}, k) \\
&P \leftarrow \text{Planner}(I_{meta}, \mathcal{C}_{graph}, \mathcal{C}_{exp})
\end{aligned}
\label{eq:planning_process}
\end{equation}
Subsequently, the \textbf{Actor Agent} executes the plan. 
Unlike the free exploration in phase 1, the policy here is conditioned on $P$ to ensure goal-directed interaction, generating a new trajectory $\tau_{new}$:
\begin{equation}
a_t \sim \pi_{\text{actor}}(a_t \mid o_t, h_t, P)
\end{equation}
Finally, the \textbf{Judger Agent} evaluates $\tau_{new}$ and the terminal observation $o_T$ to perform a dual-update to the Experience Library $\mathcal{L}$: successful trajectories are abstracted into reusable workflows, while decision points from both successes and failures are distilled into heuristic rules. 
\begin{equation}
    \mathcal{L}_{t+1} \leftarrow \mathcal{L}_t \cup \text{Judger}(\tau_{new},o_T, I_{meta}, P)
\end{equation}
This loop creates a virtuous cycle: as $\mathcal{L}$ expands, the Planner generates increasingly feasible plans, leading to a denser graph. More details and statistics of graph evolution are provided in the Technical Supplement.

\subsection{Semantic Walking and Synthesis}
\label{sec:synthesis}

In \textit{Autonomous Stage}, human users can efficiently navigate websites by utilizing an internal mental map.
In our framework, the constructed graph $\mathcal{G}$ serves as an externalized map of the website. 
This stage leverages LLM-guided graph traversal to extract the task-completion knowledge encoded in $\mathcal{G}$ and synthesize coherent, long-horizon trajectories.

\paragraph{Semantic Walking}
Unlike naive random walk that produce locally valid but aimless trajectories, Semantic Walker aims to sample paths accomplishing long-horizon, complex goals.
To initiate a walking episode, we sample a seed workflow $w_{seed}$ from the Experience Library $\mathcal{L}$ to serve as a high-level guide.
The walking process maintains a dynamic Refined Intent $I_{task}$, initialized as empty, which evolves as the agent traverses the graph (see the Technical Supplement for a case study). 
At each step $t$, the \textbf{Walker Agent} perceives the current observation $o_t$ and the trajectory history $\tau_t$. 
Its objective is to select a logical next step from the set of verified outgoing edges $\mathcal{E}_{out}(v_t)$, guided by the current intent $I_{task}^t$ and the seed $w_{seed}$. 
It dynamically updates $I_{task}^{t+1}$ to accommodate available actions. 
This selection and refinement process is formulated as:
\begin{equation}
\begin{split}
    (e_{next}, &I_{task}^{t+1}) \leftarrow 
    \text{Walker}(\tau_t, o_t, \mathcal{E}_{out}(v_t), I_{task}^t, w_{seed})
\end{split}
\end{equation}
The walking process terminates when the Walker identifies a logical task closure or determines that there is no valid progression.
In practice, we adjust the Walker sampling temperature to balance exploration and exploitation.

\begin{table}[t]
\centering
\small
\resizebox{\columnwidth}{!}{\begin{tabular}{clll}
\toprule
\textbf{Phase} & \textbf{API Call} & \textbf{Compute Complexity} & \textbf{Time}\\
\midrule
1    & $\mathcal{O}(N_1 \cdot L)$ & $\mathcal{O}(N_1 \cdot L)$  & 14 h \\
2 & $\mathcal{O}(N_2 \cdot L)$ & $\mathcal{O}(N_2 (V + E + |\mathcal{L}|))$ & 51 h \\
3    & $\mathcal{O}(N_3 \cdot L)$ & $\mathcal{O}(N_3 \cdot L)$ & 33 h \\
\bottomrule
\end{tabular}}
\caption{Time and compute complexity analysis.}
\label{tab:complexity}
\end{table}

\paragraph{Reverse Synthesis}
Once $\hat{\tau} = (o_0, a_0, \dots, o_T)$ is sampled, we perform reverse synthesis to generate training supervision.
First, the \textbf{Synthesizer} LLM reads the sequence of page summaries $S$ and the raw observation $o_T$, infers a high-level user query $\hat{q}$ and the final answer $\hat{A}$. 
Subsequently, it rationalizes each transition, adding step-specific Chain-of-Thought (CoT) reasoning to every action. To enforce quality control, an LLM evaluator scores the synthesized task-trajectory pairs based on logical coherence and task completion; only trajectories meeting the quality thresholds are retained.
The entry added to our synthetic dataset $\mathcal{D}_{syn}$ is:
\begin{equation}
    \mathcal{D}_{i} = (\hat{q}, o_0, \langle \text{CoT}_0,a_0 \rangle, \dots, o_T, \hat{A})
\end{equation}
By grounding task generation in verified interaction sequences, this paradigm produces highly executable, coherent supervision while reducing trajectory noise and task hallucination.

\paragraph{Policy Training}

Following previous works~\citep{DBLP:journals/corr/abs-2507-04370, sun-etal-2025-os}, we adopt a two-stage training paradigm: a TextUI warmup phase followed by joint Planning and Action fine-tuning on our synthesized data. This approach equips the agent with fundamental UI grounding, high-level reasoning for task planning, and robust low-level execution capabilities. Detailed loss formulations and training setups are provided in the Technical Supplement.

\begin{table*}[t]
\centering
\small
\resizebox{1.8\columnwidth}{!}{\begin{tabular}{llcccccc}
\toprule

\textbf{Backbone Model} & \textbf{Method} & \textbf{Shopping} & \textbf{CMS} & \textbf{Reddit} & \textbf{Gitlab} & \textbf{Maps} & \textbf{Overall}\\
\midrule
Gemini2.5-Flash & CoT & 18.18 & 24.56 & 30.78 & 21.43 & 21.88 & 22.57 \\
GPT-5.1 & CoT & 16.36 & 22.81 & 26.92 & 30.36 & 28.13 & 24.34 \\

\midrule
\midrule

\multirow{5}{*}{Gemma3-12B} 
 & CoT & 14.55 & 10.53 & 7.69 & 8.93 & 12.50 & 11.06 \\
 & AgentTrek$^{*}$ & 14.55 & 12.28 & 3.85 & 17.86 & 9.38 & 12.83 \\
 & OS-Genesis & 12.73 & 19.30 & 7.69 & 16.07 & 28.13 & 16.81 \\
 & SynthAgent & \textbf{27.27} & 19.30 & 26.92 & 21.43 & 25.00 & 23.45 \\
 & \textbf{WebLinker} & \textbf{27.27} & \textbf{24.56} & \textbf{38.46} & \textbf{35.71} & \textbf{31.25} & \textbf{30.53} \\
 
\midrule
\midrule

\multirow{5}{*}{Qwen2.5-7B} 
 & CoT & 12.73 & 10.53 & 3.85 & 5.36 & 12.50 & 9.29 \\
 & AgentTrek$^{*}$ & 14.55 & 12.28 & 3.85 & 5.36 & 12.50 & 10.18 \\
 & OS-Genesis & 16.36 & 22.81 & 3.85 & 16.07 & 15.62 & 16.37 \\
 & SynthAgent & 21.82 & 19.30 & 19.23 & 23.21 & 21.88 & 21.24 \\
 & \textbf{WebLinker} & \textbf{25.45} & \textbf{29.82} & \textbf{34.62} & \textbf{32.14} & \textbf{31.25} & \textbf{30.09} \\

\bottomrule
\end{tabular}
}
\caption{
Performance comparison on WebArena. OS-Genesis and SynthAgent are re-implemented with GPT-5.1. $^{*}$AgentTrek uses its publicly available final trajectories, since the raw tutorial and tutorial-to-trajectory procedure are not released.
}
\label{tab:main_results}
\end{table*}

\paragraph{Complexity and Cost}

As shown in Table~\ref{tab:complexity}, the API call complexity scales linearly with interaction steps across all three phases.
The overall algorithmic complexity of our framework is on par with existing synthetic data generation pipelines~\citep{sun-etal-2025-os, DBLP:journals/corr/abs-2511-06101}. 
Furthermore, the financial cost is modest: our method incurs an average API cost of only \$0.23 per high-quality trajectory.
Detailed calculations of runtime and cost comparisons are provided in the Technical Supplement.

\section{Experiments}

In the main experiments, we evaluate performance on WebArena and Mind2Web against recent synthetic trajectory generation baselines, analyze the quality of synthesized trajectories, and perform ablations. The Technical Supplement provides browser replay, graph-recomposition and synthesis-model ablations, matched-scale comparisons, graph robustness tests, and human audits of correctness, diversity, and workflow complexity.

\subsection{Experimental Setup}

\paragraph{Evaluation Benchmarks}
We conduct our evaluation on two benchmarks: (1) \textbf{WebArena}~\citep{DBLP:conf/iclr/ZhouX0ZLSCOBF0N24}, a realistic testbed across diverse domains, including e-commerce (Shopping), content management systems (CMS), social forums (Reddit), software development platforms (Gitlab) and Maps. All websites in WebArena are self-hosted locally using Docker containers.  (2) \textbf{Mind2Web}~\citep{DBLP:conf/nips/DengGZCSWSS23}, which we employ to assess the agent's out-of-domain generalization on real-world websites across three test splits: Cross-Task, Cross-Website, and Cross-Domain. Generally, WebArena is considered more challenging as it requires agents to execute complex, long-horizon operations. 

\paragraph{Model Settings}
We use the GPT-5.1 model for data collection and reverse synthesis pipeline.
We select two open-weight models as backbone models for constructing web agents:
Gemma3-12B-Instruct~\citep{DBLP:journals/corr/abs-2503-19786} and Qwen2.5-7B-Instruct~\citep{DBLP:journals/corr/abs-2412-15115}.
Detailed training hyperparameters and synthesis prompts are provided in the Technical Supplement.

\paragraph{Baselines}
We compare WebLinker against the following baselines: 
(1) Chain-of-Thought (CoT), which evaluates the backbone models without fine-tuning to assess inherent capabilities; 
(2) AgentTrek~\citep{DBLP:conf/iclr/XuLSWWMX025}, which converts static web tutorials into executable training tasks; 
(3) OS-Genesis~\citep{sun-etal-2025-os}, a reverse-synthesis method generating tasks from random exploration snapshots; 
and (4) SynthAgent~\citep{DBLP:journals/corr/abs-2511-06101}, which introduces dual refinement of tasks and trajectories to mitigate hallucinations and noise.
To ensure a fair comparison, we follow prior practice in controlling both the synthesis model and training data scale~\citep{sun-etal-2025-os, DBLP:journals/corr/abs-2511-06101}. Specifically, we regenerate OS-Genesis and SynthAgent data with GPT-5.1 under the same WebArena setup, and uniformly sample 1K trajectories from each method for training. We also use Accessibility Tree observations as the input for all methods.

\begin{table*}[t]
\small
\centering
\begin{tabular}{l ccc ccc ccc}
\toprule
\multirow{2}{*}{\textbf{Method}} & \multicolumn{3}{c}{\textbf{Cross-Domain}} & \multicolumn{3}{c}{\textbf{Cross-Website}} & \multicolumn{3}{c}{\textbf{Cross-Task}} \\
\cmidrule(lr){2-4} \cmidrule(lr){5-7} \cmidrule(lr){8-10} 
 & \textbf{Step SR} & \textbf{Op.F1} & \textbf{Ele.Acc} & \textbf{Step SR} & \textbf{Op.F1} & \textbf{Ele.Acc} & \textbf{Step SR} & \textbf{Op.F1} & \textbf{Ele.Acc} \\
\midrule

\multicolumn{10}{l}{\cellcolor{gray!15}\textbf{Setting 1: Trained on Mind2Web Training Set + Synthetic Data}} \\
\midrule
Mind2Web Only & 41.55 & 67.92 & 44.46 & 38.89 & 66.98 & 42.09 & 47.80 & 74.78 & 51.09 \\
+ AgentTrek & 43.49 & 68.80 & 46.85 & \textbf{43.84} & 67.72 & 44.57 & 50.76 & 75.74 & 53.82 \\
+ OS-Genesis & 43.87 & 68.86 & 46.37 & 41.08 & 67.01 & 45.08 & 51.48 & 76.44 & 55.12 \\
+ SynthAgent & 44.26 & 68.68 & 47.00 & 42.24 & 68.34 & 46.49 & 51.84 & 75.02 & 54.85 \\
\textbf{+ WebLinker} & \textbf{45.07} & \textbf{69.63} & \textbf{47.66} & 43.01 & \textbf{69.30} & \textbf{46.81} & \textbf{53.15} & \textbf{77.40} & \textbf{56.86} \\

\midrule
\multicolumn{10}{l}{\cellcolor{gray!15}\textbf{Setting 2: Trained on Synthetic Data Only}} \\
\midrule
Qwen2.5-7B & 16.17 & 43.12 & 25.49 & 12.38 & 39.31 & 24.03 & 17.31 & 41.96 & 21.78 \\
+ AgentTrek & 27.35 & \textbf{64.51} & 30.68 & 23.31 & 59.64 & 25.81 & 24.93 & 68.14 & 28.51 \\ 
+ OS-Genesis & 25.02 & 61.42 & 28.17 & 18.74 & 58.46 & 22.28 & 25.81 & \textbf{68.53} & 29.59  \\
+ SynthAgent  & 27.04 & 60.65 & 31.24 & 21.98 & 57.73 & 27.95 & 28.65 & 66.20 & 32.47 \\ 
\textbf{+ WebLinker} & \textbf{29.65} & 62.87 & \textbf{33.44} & \textbf{24.24} & \textbf{59.78} & \textbf{30.03} & \textbf{29.81} & 66.69 & \textbf{34.19} \\

\bottomrule
\end{tabular}

\caption{Out-of-domain generalization performance on the Mind2Web benchmark.}
\label{tab:mind2web}
\end{table*}

\begin{figure*}[t]
  \includegraphics[width=2\columnwidth]{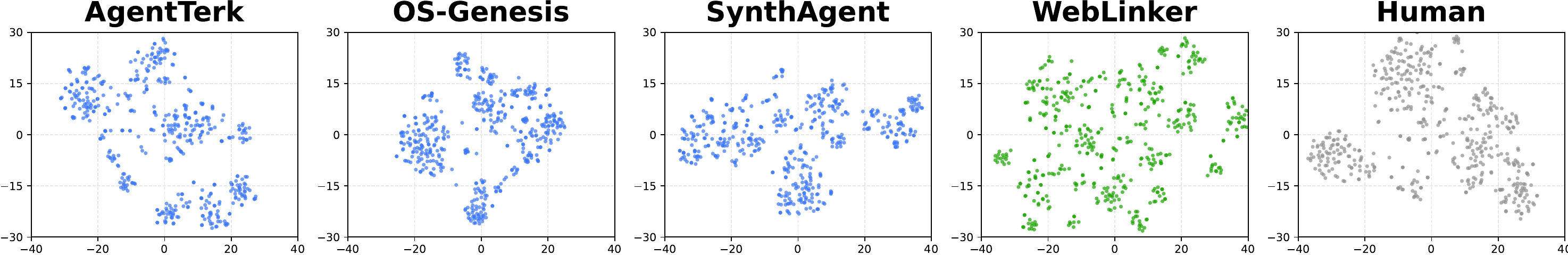}
  \caption{t-SNE visualization of instruction embeddings generated by different methods.}
  \label{fig:tsne}
\end{figure*}

\subsection{Main Results}
\label{sec:main_results}

\paragraph{WebLinker significantly boosts success rates on complex web tasks.}
The overall performance of WebLinker on the WebArena benchmark is summarized in Table~\ref{tab:main_results}. From the results, we have the following observations:
(1) Fine-tuning with our synthesized data yields substantial and consistent improvements over the few-shot CoT baselines across both Gemma3-12B and Qwen2.5-7B architectures. 
(2) Our specialized open-source models achieve overall success rates of  \textbf{30.53\%} and \textbf{30.09\%}, respectively, successfully outperforming the powerful proprietary model GPT-5.1 (24.34\%). 
(3) When compared to advanced synthetic data methods, it significantly outperforms AgentTrek, whose reliance on static tutorials lacks dynamic grounding and frequently triggers invalid navigation, violating isolated environment constraints.
(4) WebLinker effectively surpasses existing reverse-synthesis pipelines, including OS-Genesis and SynthAgent. While OS-Genesis is fundamentally constrained by random exploration and single-step task proposals, SynthAgent attempts to mitigate these issues through the dual refinement of tasks and trajectories. However, WebLinker still maintains a lead over SynthAgent (\textbf{+8.85\%} on Qwen2.5 and \textbf{+7.08\%} on Gemma3). These results demonstrate the training value of constructing coherent supervision from graph-grounded interaction knowledge.

\paragraph{WebLinker generalizes well on unseen websites.}
To evaluate the generalization capabilities on unseen real-world websites, we report the results on the Mind2Web benchmark in Table~\ref{tab:mind2web}. 
Under the synthetic-only setting, fine-tuning with our generated trajectories lifts the base model's performance across all unfamiliarity levels. On the Cross-Domain split, WebLinker achieves a Step SR of 29.65\% using purely synthetic supervision, recovering approximately 71\% of the performance attained by training on the human-curated Mind2Web training set. We further analyze this transfer behavior with an In-Domain-Adjacent/OOD split in the Technical Supplement.
Furthermore, under the Mind2Web-plus-synthetic setting, our synthetic data is complementary to existing human annotations. Combining our generated data with the Mind2Web training set brings additional performance gains, improving the Cross-Domain Step SR from 41.55\% to 45.07\%. 
These results confirm that the semantically coherent and executable trajectories synthesized by WebLinker act as effective augmentation for generalizing to open-world web environments. 

\begin{figure}[t]
  \centering
  \includegraphics[width=0.85\columnwidth]{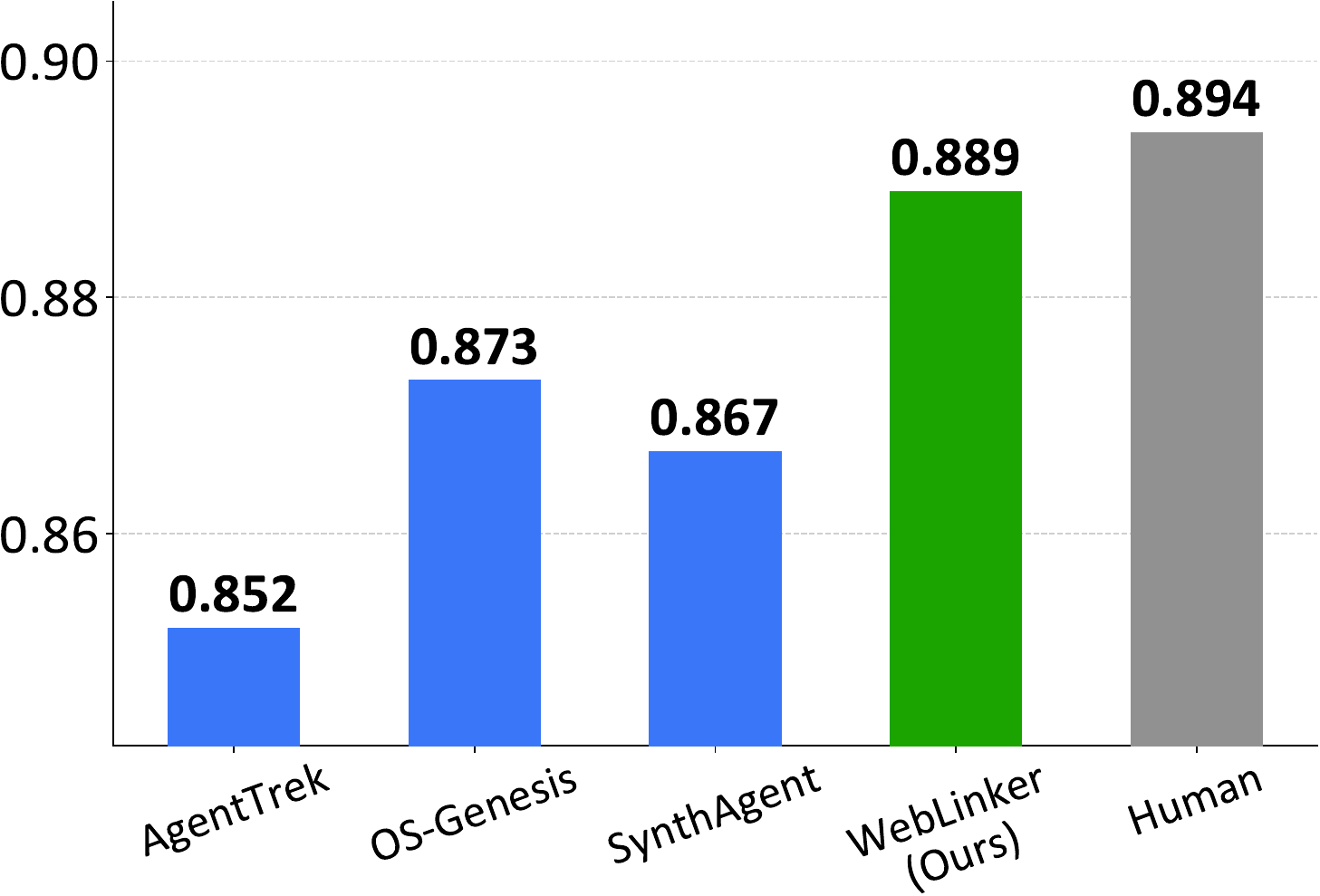}
  \caption{Comparison of instruction diversity between different synthetic data and human data, measured by average cosine distance.}
  \label{fig:instruction_diversity}
\end{figure}

\begin{table}[t]
\centering
\small
\begin{tabular}{l|ccc}
\toprule
\textbf{Method} & \textbf{Coherence} & \textbf{Completion} & \textbf{Avg. Steps} \\

\midrule
Human          & 4.62 & 3.98 & 8.42 \\
\midrule
AgentTrek      & 3.88 & 2.56 & 12.56 \\
OS-Genesis     & 4.34 & 3.89 & 6.29 \\
SynthAgent       & 4.37 & 4.26 & 8.83 \\
\midrule
\textbf{WebLinker} & 4.69 & 4.84 & 8.35 \\
\bottomrule
\end{tabular}
\caption{Statistics of trajectory quality across various synthetic datasets and human data, evaluated by GPT-5.1 based on logical coherence and task completion.}
\label{tab:data_quality}
\end{table}

\section{Analysis}

\subsection{Synthetic Data Quality}

Ensuring the diversity and quality of synthesized tasks is a fundamental prerequisite for training robust and generalizable web agents. 
To gauge the gap between synthetic tasks and real-world user intents, we additionally incorporate manually curated WebArena instructions from \citet{ICLR2025_eea71dc5} as a human data benchmark. For a fair analysis, we randomly sample 500 tasks and their corresponding trajectories from each synthetic dataset and the human data.

\paragraph{Task Diversity.}
We quantify instruction diversity by computing the average cosine distance among their text embeddings.
As illustrated in Figure~\ref{fig:instruction_diversity}, WebLinker achieves the highest diversity score (\textbf{0.889}) among synthetic methods, closest to the upper bound of human data (0.894).
This conclusion is further corroborated by the t-SNE visualization in Figure~\ref{fig:tsne}, where a more dispersed distribution of points signifies greater task diversity rather than redundant clustering.
The visual evidence confirms that the instruction distribution of WebLinker is widely dispersed, demonstrating its strong capability in generating highly diverse web tasks.

\paragraph{Trajectory Quality.}
To assess trajectory quality, we employ GPT-5.1 as an evaluator to score the sampled trajectories based on two criteria (detailed in the Technical Supplement): \textit{Trajectory Coherence (1-5)}, which assesses the logical flow and efficiency of the sequence, and \textit{Task Completion (1-5)}, which evaluates functional correctness. As shown in Table~\ref{tab:data_quality}, AgentTrek scores the lowest in completion, as its reliance on static tutorials struggles to adapt to dynamic web environments, frequently resulting in excessively long trajectories that are forcefully truncated. OS-Genesis also suffers from noticeable trajectory noise and lower completion due to its unconstrained random exploration. Human-annotated trajectories also exhibit sub-optimal completion rates, highlighting the inherent difficulty of flawlessly executing long-horizon web tasks. In contrast, WebLinker achieves the highest scores in both Coherence (\textbf{4.69}) and Completion (\textbf{4.84}). These results demonstrate the quality of graph-grounded supervision. An additional browser study achieves 98.8\% replay success over 250 trajectories; replay details, human audits, and cross-judge analyses are provided in the Technical Supplement.

\begin{table}[t]
\centering
\small
\renewcommand{\arraystretch}{1.2}
\resizebox{\columnwidth}{!}{\begin{tabular}{l|ccc|cc}
\toprule
\textbf{Configuration} & \textbf{Shopping} & \textbf{Reddit} & \textbf{Gitlab} & \textbf{Avg.} \\
\midrule
\textbf{WebLinker} & \textbf{25.45} & \textbf{34.62} & \textbf{32.14} & \textbf{29.93} \\
\midrule
w/ Random Walk        &  7.27 & 11.54 &  8.93 &  8.76  \\
w/o Densification   & 14.55 & 15.38 & 12.50 & 13.87  \\
w/o Experience Library   & 14.55 & 19.23 & 16.07 & 16.06  \\
w/o Quality Filtering & 18.18 & 26.92 & 26.79 & 23.36  \\
\bottomrule
\end{tabular}}
\caption{Ablation study of WebLinker on the WebArena benchmark, using Qwen2.5-7B as the backbone.}
\label{tab:ablation}
\end{table}

\subsection{Ablation Study}
\label{sec:ablation}

To quantify the contribution of each component in WebLinker, we compare the full framework against four degraded configurations (Table~\ref{tab:ablation}). 
(1) \textbf{w/ Random Walk} replaces the Semantic Walker with a naive random walk strategy; this causes the most drastic performance drop to 8.76\%, as the sampled trajectories lack long-horizon logic, causing the fine-tuned agent to adopt aimless wandering behaviors when encountering complex states.
(2) \textbf{w/o Densification} relies solely on the Explorer Agent for discovery. The graph only captures shallow links with superficial exploration. This restricts the synthesizer to generating simple navigation tasks rather than deep, multi-step interactions.
(3) \textbf{w/o Experience Library} disables the persistent memory module in Phase 2. Without accumulating past trials into reusable workflows and rules, the agent lacks prior guidance for subsequent planning. Consequently, the exploration lacks sufficient depth, failing to capture advanced website functionalities or correct procedural sequences, which limits the overall performance to 16.06\%.
(4) \textbf{w/o Quality Filtering} bypasses the final LLM-based evaluation; training on these unfiltered, noisy trajectories forces the model to learn sub-optimal actions, which directly degrades its execution efficiency and task success rate to 23.36\%.
Using the same collection logs, graph recomposition achieves 29.93\% success versus 18.25\% for original-trajectory synthesis; controlled settings and synthesis-model ablations appear in the Technical Supplement.

\begin{figure}[t]
  \centering
  \includegraphics[width=0.8\columnwidth]{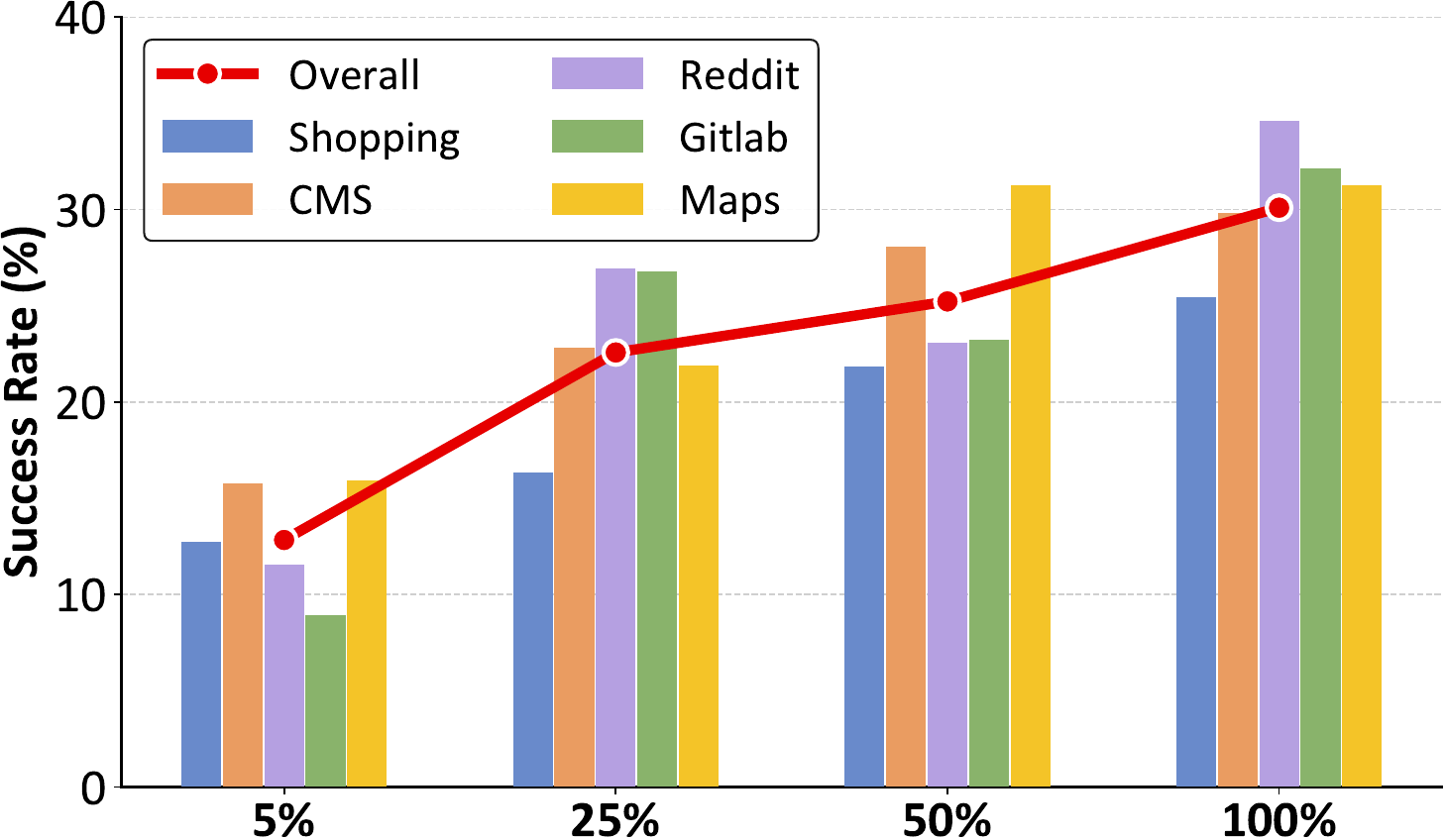}
  \caption{Performance of WebLinker across varying synthetic data scales on WebArena.}
  \label{fig:data_scale}
\end{figure}

\subsection{Data Scaling}

To evaluate scalability, we train Qwen2.5-7B on 50, 250, 500, and 1,000 synthetic trajectories. As illustrated in Figure~\ref{fig:data_scale}, the overall success rate consistently improves as the data volume expands, growing from 12.83\% at the 5\% scale to 30.09\% with the full dataset. Remarkably, training with just 50\% of the data yields an overall success rate of 25.22\%, which already surpasses the performance of the powerful proprietary GPT-5.1 model (24.34\%). Matched-scale comparisons in the Technical Supplement further show that 250 WebLinker trajectories outperform 1,000 SynthAgent trajectories (22.57\% vs. 21.24\%).

\section{Conclusion}

We introduce \textbf{WebLinker}, a trajectory synthesis pipeline for web agents.
By constructing a verified State-Transition Graph via experience-augmented exploration and employing a semantic walker for trajectory sampling, our approach significantly reduces task hallucination and trajectory noise compared to prior methods, delivering highly executable, coherent supervision grounded in accumulated interaction knowledge.
 Experiments on the WebArena benchmark demonstrate that our method significantly outperforms strong baselines, highlighting the role of structured memory and rigorous grounding in advancing autonomous web agents.

\section*{Acknowledgments}

This work is mainly supported by the National Natural Science Foundation of China (NSFC) under Grant No. 62402424. This work is supported by MYbank, Ant Group. Haobo Wang is also supported by the Ningbo Yongjiang Talent Introduction Programme (No. 2023A-399-G).

\bibliography{custom}
\clearpage
\appendix
\setcounter{secnumdepth}{1}

\section{Experimental Details}
\label{app:benchmark}

\subsection{WebArena}

\paragraph{Environment}
We conduct evaluations on WebArena~\citep{DBLP:conf/iclr/ZhouX0ZLSCOBF0N24}, a realistic and reproducible web environment. 
The full benchmark consists of 812 challenging web navigation tasks derived from 241 human-written task templates, spanning five domains: E-commerce (Shopping), Content Management Systems (CMS), Social Forums (Reddit), Software Development (Gitlab), and Map Navigation.
Due to the high computational cost of browser interactions, we follow prior work~\citep{sun-etal-2025-os} and utilize a subset of 226 tasks for evaluation. 
This subset includes one task per template and excludes tasks requiring cross-website navigation to ensure stability.
The distribution of tasks across domains is: Shopping (55), CMS (57), Reddit (26), Gitlab (56), and Maps (32).
We self-host the evaluation environment using the official Docker containers on an Alibaba Cloud server instance (Instance Type: \texttt{ecs.c9i.3xlarge}, with a 1000 GB storage volume).

\paragraph{Action Space}
The action space for our agents is detailed in Table~\ref{tab:action_space}. 
It encompasses standard browser interactions such as clicking, typing, and scrolling, as well as tab management actions. 

\begin{table}[h]
\centering
\small
\resizebox{\columnwidth}{!}{\begin{tabular}{lp{5cm}}
\toprule
\textbf{Action} & \textbf{Description} \\
\midrule
\texttt{click [id]} & Clicks on the element with \texttt{id}. \\
\texttt{type [id] [text]} & Types \texttt{text} into the field with \texttt{id}. \\
\texttt{hover [id]} & Hovers on an element with \texttt{id}. \\
\texttt{scroll [down|up]} & Scrolls the page up and down. \\
\texttt{press [key\_comb]} & Simulates a keyboard shortcut. \\
\midrule
\texttt{new\_tab} & Opens a new, empty browser tab. \\
\texttt{tab\_focus [index]} & Switches focus to the tab with \texttt{index}. \\
\texttt{close\_tab} & Closes the currently active tab. \\
\texttt{goto [url]} & Navigates to the specified \texttt{url}. \\
\texttt{go\_back} & Navigates to the previous page. \\
\texttt{go\_forward} & Navigates to the next page. \\
\midrule
\texttt{stop [answer]} & Terminates the task. \\
\bottomrule
\end{tabular}
}
\caption{The action space for the web environment.}
\label{tab:action_space}
\end{table}

\paragraph{Agent Framework}
We use a ReAct-based~\citep{DBLP:conf/iclr/YaoZYDSN023} framework for our agent execution.
At each step, the agent receives a text-based Accessibility Tree (A11y) as the primary observation. The A11y tree provides a structured, hierarchical representation of the webpage's DOM, capturing essential element attributes (e.g., roles, names, states) while filtering out redundant visual noise. 
The agent interleaves reasoning (Thought) and acting (Action). The execution continues until one of the following conditions is met:
    (1) The agent explicitly outputs the \texttt{stop [answer]} action. If the task requires a specific answer, it is provided in the brackets; if the agent determines the task is impossible, it outputs \texttt{stop [N/A]}.
    (2) The maximum step budget (set to 20 steps) is exhausted, in which case the task is forced to stop.

\paragraph{Baseline Settings}
To ensure a fair comparison, we control three factors: the synthesis model, training data scale, and training methodology. Following prior practice~\citep{sun-etal-2025-os, DBLP:journals/corr/abs-2511-06101}, we regenerate OS-Genesis and SynthAgent data with GPT-5.1 under the same WebArena setup, and uniformly sample 1K trajectories from each synthetic-data method for training. Moreover, all baseline models undergo the same \textit{TextUI Warmup} phase described in the \textit{Training Methodology} paragraph of this supplement prior to trajectory fine-tuning, eliminating performance variances caused by fundamental perception gaps. Evaluation runs are conducted once with temperature set to 0.

Notably, we make the action spaces of all baselines to adhere to the WebArena format defined in Table~\ref{tab:action_space}. For SynthAgent~\citep{DBLP:journals/corr/abs-2511-06101}, we reprocess the public raw trajectories, mapping their dictionary-based format to our command string format. For instance, actions like \texttt{\{'action\_type': 'none', 'value': ...\}} are converted to \texttt{stop [answer]}, while failure logs are mapped to \texttt{stop [N/A]}. For AgentTrek~\citep{DBLP:conf/iclr/XuLSWWMX025}, the original open-source data use a function call style of operation that is incompatible with WebArena, so we convert operations such as \texttt{fill(id, text)}  to the canonical \texttt{type [id] [text] [1]}, and \texttt{send\_msg\_to\_user} is aligned with \texttt{stop [answer]}. We use the same action space with OS-Genesis~\citep{sun-etal-2025-os}.

\subsection{Mind2Web}
\label{app:mind2web}

\paragraph{Dataset and Action Space}
Mind2Web~\citep{DBLP:conf/nips/DengGZCSWSS23} is a comprehensive dataset designed to evaluate the capabilities of agent in real-world web navigation. The evaluation is conducted across three test splits: (1) \textbf{Cross-Task}, encompassing 177 tasks from 64 familiar websites; (2) \textbf{Cross-Website}, featuring 142 tasks from 10 unseen websites within familiar domains; and (3) \textbf{Cross-Domain}, comprising 694 tasks spanning 53 websites from two entirely unseen top-level domains. 
The action space is abstracted into three common operations: \texttt{Click} (also incorporates \texttt{Hover} and \texttt{Press Enter} to minimize ambiguity), \texttt{Type}, and \texttt{Select Option}. Notably, for \texttt{Type} and \texttt{Select Option}, the agent is required to predict an additional value as an argument.

\paragraph{Evaluation Methodology}
Following \citet{DBLP:conf/nips/DengGZCSWSS23}, we formulate the web interaction as a candidate selection problem. We first employ a fine-tuned DeBERTa-v3-base model~\citep{DBLP:conf/iclr/HeLGC21} to rank and filter the parsed DOM tree, extracting the Top-25 ranking results to form a manageable candidate pool. Subsequently, we construct a multiple-choice prompt, instructing the LLM to select the correct target element from this candidate pool and predict the required operation.

\paragraph{Metrics}
During the evaluation, each step of the task is independently evaluated based on the ground-truth action provided. We report the following metrics to assess the agent's step-wise performance: Element Accuracy (Ele. Acc.), which measures the accuracy of predicting the correct HTML element to act on; Operation F1 (Op. F1), which calculates the token-level F1 score for the predicted operation; and Step Success Rate (Step SR), a stringent metric indicating the percentage of successfully executed steps.

\section{Model and Training Details}
\label{app:training}

\paragraph{Qwen2.5-7B-Instruct.}
Qwen2.5~\citep{DBLP:journals/corr/abs-2412-15115} is pre-trained on a massive corpus of 18 trillion tokens to establish a robust foundation for general reasoning and employs a sophisticated post-training regimen involving over 1 million high-quality SFT samples and a multi-stage reinforcement learning strategy. 
These enhancements yield exceptional capabilities in instruction following and structured data understanding, which are critical for processing the hierarchical Accessibility Tree in web navigation tasks. 

\paragraph{Gemma3-12B-Instruct.}
Gemma 3~\citep{DBLP:journals/corr/abs-2503-19786} introduces a novel hybrid attention architecture that interleaves local sliding window attention with global attention at a 5:1 ratio. 
This design significantly reduces KV-cache memory consumption, enabling the efficient processing of context windows up to 128K tokens without sacrificing performance. 
In the context of web agents, this extended capacity is instrumental for ingesting comprehensive Accessibility Trees and interaction histories without truncation. 

\paragraph{Data Format}
We adhere to the data formatting standards of WebArena to construct our training data.
This ensures consistency between the synthetic training samples and the evaluation environment, minimizing domain shift.
The detailed system prompts and instruction formats used for training are presented in Table~\ref{tab:webarena_prompt}.

\paragraph{Hyperparameters}
We implement supervised fine-tuning (SFT) using the \texttt{LLaMA-Factory} framework~\citep{DBLP:conf/acl/ZhengZZYL24}. 
Training is conducted on 8 Nvidia A100 GPUs, with full parameter optimization and gradient checkpointing.
We use the default hyperparameter configurations for both Qwen2.5 and Gemma3, which are listed in Table~\ref{tab:hyperparams}.

\begin{table}[t]
\centering
\small
\renewcommand{\arraystretch}{1.2}
\begin{tabular}{lc}
\toprule
\textbf{Hyperparameter} & \textbf{Value} \\
\midrule
Optimizer & AdamW \\
Precision & bfloat16 \\
Train Batch Size & 128 \\
Learning Rate & 1.0e-5 \\
LR Scheduler & Cosine \\
Warmup Ratio & 0.1 \\
Number of Train Epochs & 1 \\
Max Sequence Length & 8192 \\ Gradient Clipping & 1.0 \\
\bottomrule
\end{tabular}
\caption{Hyperparameters used for SFT training.}
\label{tab:hyperparams}
\end{table}

\begin{figure*}[t]
  \includegraphics[width=2\columnwidth]{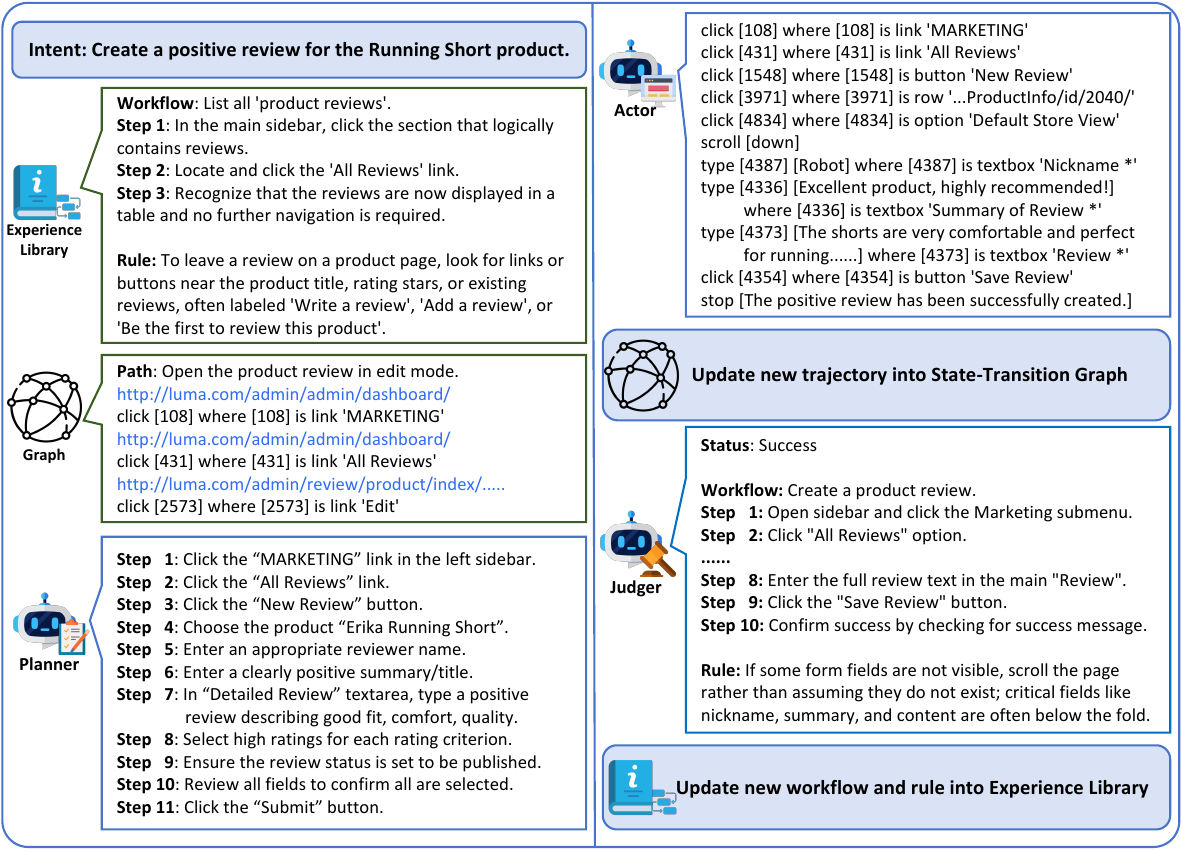}
  \caption{Case study of Functional Graph Densification (Phase 2). The Planner generates an initial plan based on retrieved path and workflow. After the Actor executes the plan, the Judger evaluates the trajectory to abstract verified workflows and rules. And the graph becomes increasingly dense with validated functional transitions.}
  \label{fig:case_study_phase2}
\end{figure*}

\paragraph{Training Methodology}
We adopt a two-stage training paradigm to equip agents with both UI understanding and reasoning capabilities.

\textit{Stage 1: TextUI Warmup.} 
Following \citet{DBLP:journals/corr/abs-2507-04370}, before trajectory-level fine-tuning, we first conduct a TextUI warmup phase. The agent is trained on element-grounding tasks, enhancing the agent's fundamental perception without requiring complex planning logic.

\textit{Stage 2: Trajectory Fine-Tuning.}
After the warmup, we fine-tune the agent on our synthesized dataset $\mathcal{D}_{syn}$. 
Following \citet{sun-etal-2025-os},
given the interaction history $h$, current observation $o$, high-level user query $q$, and the local intent (CoT) $c_t$: 
the Planning Training objective optimizes the agent to generate the full reasoning chain, predicting both the local intent $c_t$ and the subsequent action $a_t$ conditioned on the global query $q$.
The Action Training objective strengthens execution robustness by requiring the agent to predict the action $a_t$ conditioned \textit{solely} on the local intent $c_t$, without access to the high-level query.
The total loss $\mathcal{L}$ is formulated as:
\begin{equation}
\begin{aligned}
    &\mathcal{L}_{\text{plan}} = - \sum \log P_{\theta}(c_t, a_t \mid o, h, q) \\
    &\mathcal{L}_{\text{act}} = - \sum \log P_{\theta}(a_t \mid o, h, c_t) \\
    &\mathcal{L} = \mathcal{L}_{\text{plan}} + \mathcal{L}_{\text{act}}
\end{aligned}
\end{equation}

\begin{table*}[t]
\centering
\small
\renewcommand{\arraystretch}{1.2}
\setlength{\tabcolsep}{8pt} \begin{tabular}{l|ccc|ccc}
\toprule
\multirow{2}{*}{\textbf{Domain}} & \multicolumn{3}{c|}{\textbf{Phase 1: Skeleton Graph}} & \multicolumn{3}{c}{\textbf{Phase 2: Dense Graph}} \\
\cmidrule{2-7}
 & \textbf{\# Nodes} & \textbf{\# Edges} & \textbf{Avg. Degree} & \textbf{\# Nodes} & \textbf{\# Edges} & \textbf{Avg. Degree} \\
\midrule
Shopping & 194 & 398 & 2.05 & 1,596 & 3,675 & 2.30 \\
CMS      & 473 & 909 & 1.92 & 1,717 & 4,747 & 2.76 \\
Reddit   & 152 & 382 & 2.51 & 911   & 3,523 & 3.87 \\
Gitlab   & 382 & 658 & 1.72 & 1,572 & 3,598 & 2.29 \\
Maps     & 100 & 512 & 5.12 & 396   & 3,560 & 8.99 \\
\midrule
\textbf{Overall} & \textbf{1,301} & \textbf{2,859} & \textbf{2.20} & \textbf{6,192} & \textbf{19,103} & \textbf{3.09} \\
\bottomrule
\end{tabular}
\caption{Topological evolution of the State-Transition Graph. The increase in Average Degree indicates a denser structure, which provides the Walker Agent with more valid options to synthesize complex and coherent trajectories.}
\label{tab:graph_evolution}
\end{table*}

\section{Implementation Details}
\label{app:implementation}

\paragraph{Exploration.} 
In the initial structural discovery phase, we prompt the LLM to generate 10 diverse functional topics for each website to maximize state-space coverage. 
Guided by these topics, the Explorer Agent conducts 50 independent exploration episodes per website. 
To ensure exploration efficiency and prevent endless cyclic navigation, the interaction horizon for each episode is limited to 20 steps. 
The prompts designed for the Explorer Agent (for action sampling) and the Observer Agent (for intent and summary synthesis) are detailed in Table~\ref{tab:prompt_explorer} and Table~\ref{tab:prompt_observer}  respectively.

\paragraph{Experience-Augmented Densification.} 
To densify graph and accumulate interaction knowledge, we execute 300 episodes per website. In each episode, the Actor Agent is constrained to a maximum of 20 interaction steps. 
To systematically push the exploration boundaries, we select the springboard node $v_{seed}$ using a weighted sampling strategy: the selection probability is inversely proportional to the node's out-degree, prioritizing frontier states with fewer explored outgoing edges. An LLM then generates a meta-intent based on $v_{seed}$ (detailed in Table~\ref{tab:prompt_generate_meta_intent}). For reproducibility, all stochastic sampling steps in this pipeline use a fixed random seed of 42.

During the context retrieval phase, the graph context $\mathcal{C}_{graph}$ is obtained by performing a Breadth-First Search (BFS) to extract routing paths from the homepage to $v_{seed}$. For the experience context $\mathcal{C}_{exp}$, we utilize the \texttt{all-MiniLM-L6-v2} embedding model to vectorize the meta-intent $I_{meta}$ and conduct a semantic similarity search within the Experience Library. 
The Planner Agent synthesizes the execution plan using a combined context of 2 navigation paths, 2 retrieved workflows, and 2 heuristic rules (see Table~\ref{tab:prompt_planner}). 
Conditioned on this generated plan, the Actor Agent then performs step-by-step interactions (see Table~\ref{tab:prompt_actor}).

Finally, the trajectory is evaluated by the LLM-based Judger Agent, which determines success or failure by verifying the final observation with the meta-intent and the plan. 
The specific prompt used for this evaluation and subsequent experience summarization is provided in Table~\ref{tab:prompt_judger}. 
Through this iterative Planner-Actor-Judger loop across all domains, we built a comprehensive Experience Library containing approximately 800 reusable workflows and 7,500 heuristic rules.

\paragraph{Semantic Walking and Synthesis.} 
To make full use of the constructed graph, we initiate 350 semantic walking episodes per website. 
During each episode, the Walker Agent navigates the graph with a maximum length constraint of 20 steps. 
To efficiently manage the LLM context window, when history trajectory is needed in the prompt, we use the concise page summaries $S$ generated by the Observer Agent rather than the token-heavy raw Accessibility Trees. 
Additionally, for the Walker Agent, the set of available options (outgoing edges) at each node undergoes a deduplication process to present a clean action space (detailed in Table~\ref{tab:prompt_walker}).
To balance the exploitation of prior experiences with the exploration of new paths, we set the LLM sampling temperature to 0.7. 
Under this setting, empirical statistics reveal that 72.34\% of the sampled trajectories closely align with or apply minor adaptations to the seed workflow, ensuring high task reliability and executability. 
The remaining 27.66\% diverge significantly from the original seed, demonstrating the Walker's capability to autonomously explore novel, physically grounded branches within the graph, thereby enhancing the diversity of the synthesized data.

\begin{figure}[t]
  \includegraphics[width=\columnwidth]{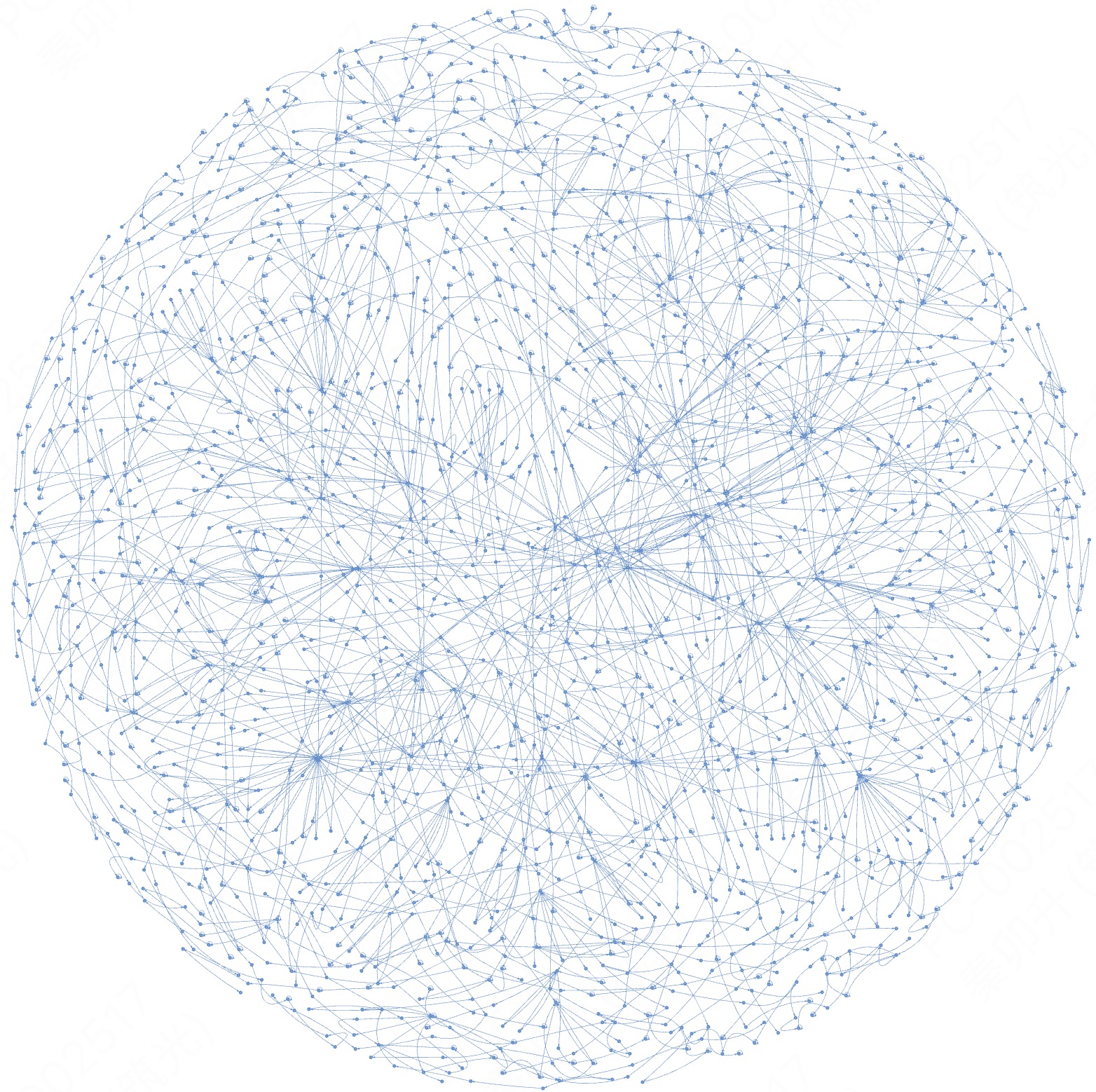}
  \caption{A visualization of the State-Transition Graph constructed for the CMS domain after Phase 2 Densification, illustrating a highly interconnected web state space rather than isolated linear trajectories.}
  \label{fig:cms_graph}
\end{figure}

\begin{table*}[t]
\centering
\small
\renewcommand{\arraystretch}{1.2}
\setlength{\tabcolsep}{8pt}
\begin{tabular}{clcccc}
\toprule
\textbf{Phase} & \textbf{Agent Role} & \textbf{Avg. Input Tokens} & \textbf{Total Episodes} & \textbf{Reqs. / Ep.} & \textbf{Input Cost (\$)} \\
\midrule
\multirow{2}{*}{1: Discovery} 
 & Explorer       & 2.0k & 250 (50$\times$5) & 20.00 & 12.50 \\
 & Observer       & 2.5k & 250 (50$\times$5) & 20.00 & 15.63 \\
\midrule
\multirow{5}{*}{2: Densification} 
 & Meta-Intent Gen. & 1.3k & 1,500 (300$\times$5) & 1.00 & 2.44 \\
 & Planner        & 2.0k & 1,500 (300$\times$5) & 1.00 & 3.75 \\
 & Actor          & 2.0k & 1,500 (300$\times$5) & 10.95 & 41.06 \\
 & Observer       & 2.5k & 1,500 (300$\times$5) & 10.95 & 51.33 \\
 & Judger         & 3.2k & 1,500 (300$\times$5) & 1.00 & 6.00 \\
\midrule
\multirow{3}{*}{3: Synthesis} 
 & Walker         & 2.2k & 1,750 (350$\times$5) & 7.35 & 35.37 \\
 & Synthesizer    & 1.8k & 1,750 (350$\times$5) & 8.35 & 32.88 \\
 & Evaluation      & 1.9k & 1,750 (350$\times$5) & 1.00 & 4.16 \\
\midrule
\rowcolor{gray!15} \multicolumn{5}{l}{\textbf{Input Cost (across 5 domains)}} & \textbf{\$205.11} \\
\rowcolor{gray!15} \multicolumn{5}{l}{\textbf{Output Cost (across 5 domains)}} & \textbf{\$60.04} \\
\rowcolor{gray!15} \multicolumn{5}{l}{\textbf{Total Cost (across 5 domains)}} & \textbf{\$265.15} \\
\rowcolor{gray!15} \multicolumn{5}{l}{\textbf{Average Cost per Valid Trajectory (1,139 retained)}} & \textbf{\$0.23} \\
\bottomrule
\end{tabular}
\caption{Detailed cost breakdown of the WebLinker data synthesis pipeline using the GPT-5.1 API. "Total Episodes" indicates the number of iterations executed across the 5 domains, and "Reqs. / Ep." represents the average number of API requests issued per episode.}
\label{tab:cost_breakdown}
\end{table*}

\begin{table*}[t]
\centering
\small
\resizebox{\textwidth}{!}{\begin{tabular}{l*{11}{r}}
\toprule
& \multicolumn{2}{c}{\textbf{Discovery}} & \multicolumn{5}{c}{\textbf{Densification}} & \multicolumn{4}{c}{\textbf{Synthesis}} \\
\cmidrule(lr){2-3}\cmidrule(lr){4-8}\cmidrule(lr){9-12}
\textbf{Metric}
& \multicolumn{1}{c}{\textbf{Explorer}} & \multicolumn{1}{c}{\textbf{Observer}}
& \multicolumn{1}{c}{\shortstack{\textbf{Meta-Intent}\\\textbf{Generator}}}
& \multicolumn{1}{c}{\textbf{Planner}} & \multicolumn{1}{c}{\textbf{Actor}}
& \multicolumn{1}{c}{\textbf{Observer}} & \multicolumn{1}{c}{\textbf{Judger}}
& \multicolumn{1}{c}{\textbf{Walker}}
& \multicolumn{1}{c}{\shortstack{\textbf{Instruction}\\\textbf{and answer}}}
& \multicolumn{1}{c}{\shortstack{\textbf{Step-level}\\\textbf{CoT}}}
& \multicolumn{1}{c}{\textbf{Evaluation}} \\
\midrule
Output tokens/call & 184.50 & 58.75 & 15.25 & 57.50 & 46.25 & 58.75 & 307.50 & 86.25 & 199.00 & 73.00 & 54.75 \\
Output cost (\$) & 9.23 & 2.94 & 0.23 & 0.86 & 7.60 & 9.65 & 4.61 & 11.09 & 3.48 & 9.39 & 0.96 \\
\bottomrule
\end{tabular}}
\caption{Output-token usage and output costs across the three synthesis phases. Output tokens/call reports average output length per request; output costs aggregate all requests for the corresponding role.}
\label{tab:output_cost_breakdown}
\end{table*}

\begin{table}[t]
\centering
\small
\begin{tabular}{clll}
\toprule
\textbf{Phase} & \textbf{API Call} & \textbf{Compute Complexity} & \textbf{Time}\\
\midrule
1    & $\mathcal{O}(N_1 \cdot L)$ & $\mathcal{O}(N_1 \cdot L)$  & 14 h \\
2 & $\mathcal{O}(N_2 \cdot L)$ & $\mathcal{O}(N_2 (V + E + |\mathcal{L}|))$ & 51 h \\
3    & $\mathcal{O}(N_3 \cdot L)$ & $\mathcal{O}(N_3 \cdot L)$ & 33 h \\
\bottomrule
\end{tabular}\caption{Time and compute complexity analysis.}
\label{tab:supplement_complexity}
\end{table}

Once a valid trajectory is sampled, the reverse synthesis pipeline operates in two stages. First, the Synthesizer Agent observes the full trajectory to generate the high-level user instruction and the final answer (see Table~\ref{tab:prompt_syn_q_a}). Second, it generates step-by-step Chain-of-Thought (CoT) reasoning to rationalize each executed action (see Table~\ref{tab:prompt_syn_cot}).

\paragraph{Data Quality Filtering.} 
To ensure only the high quality data enters the fine-tuning phase, we employ an LLM to assess the synthesized task-trajectory pairs (see Table~\ref{tab:prompt_score}). 
The evaluator scores each trajectory on a scale of 1-5 across two dimensions:
\begin{itemize}
    \item \textbf{Trajectory Coherence (1-5):} Assesses the logical flow and efficiency of the sequence. A score of 5 indicates a perfectly logical path with no redundancy, while a 1 indicates an incoherent, aimless, or repetitive loop.
    \item \textbf{Task Completion (1-5):} Evaluates functional correctness. A score of 5 means all necessary interactions are completed and the final answer is perfectly grounded, whereas a 1 denotes complete failure.
\end{itemize}
We apply a strict retention threshold, keeping only trajectories where the combined score of Coherence and Completion is $\ge 6$. 
From the initial pool of 1,750 raw trajectories (350 episodes $\times$ 5 domains), this rigorous filtering mechanism successfully retained 1,139 high-quality interaction sequences to constitute our final dataset $\mathcal{D}_{syn}$.

\section{Details of Graph Modeling and Evolution}
\label{app:graph_modeling}

\paragraph{State Abstraction and Node Merging}
To manage the dynamic nature of web pages and maintain a compact graph structure, we employ a retrieval-augmented structural similarity mechanism for state merging. 
For each newly observed webpage, we first extract its text content and utilize the BM25~\citep{DBLP:journals/ftir/RobertsonZ09} algorithm to retrieve the Top-3 candidate nodes most similar to the existing graph pool. This step effectively narrows down the comparison search space. 
Subsequently, we calculate the structural \textit{Element Difference} between the new observation and the retrieved candidates. Following~\citet{wu-etal-2024-mobilevlm}, if the difference is less than 5 UI elements (accounting for minor additions, modifications, or deletions), the states are considered equivalent.
For scrolling actions, this rule is applied to the newly visible accessibility elements; in WebArena, scrolling usually exposes enough new elements to create a distinct node.
If the threshold is met, we record the current action as a new directed edge pointing to the matched existing node; otherwise, a new node is instantiated in the graph.
In implementation, each node cluster keeps a fixed representative state, and equivalence is judged against this representative rather than all previously merged states.

\begin{figure*}[ht]
  \includegraphics[width=2\columnwidth]{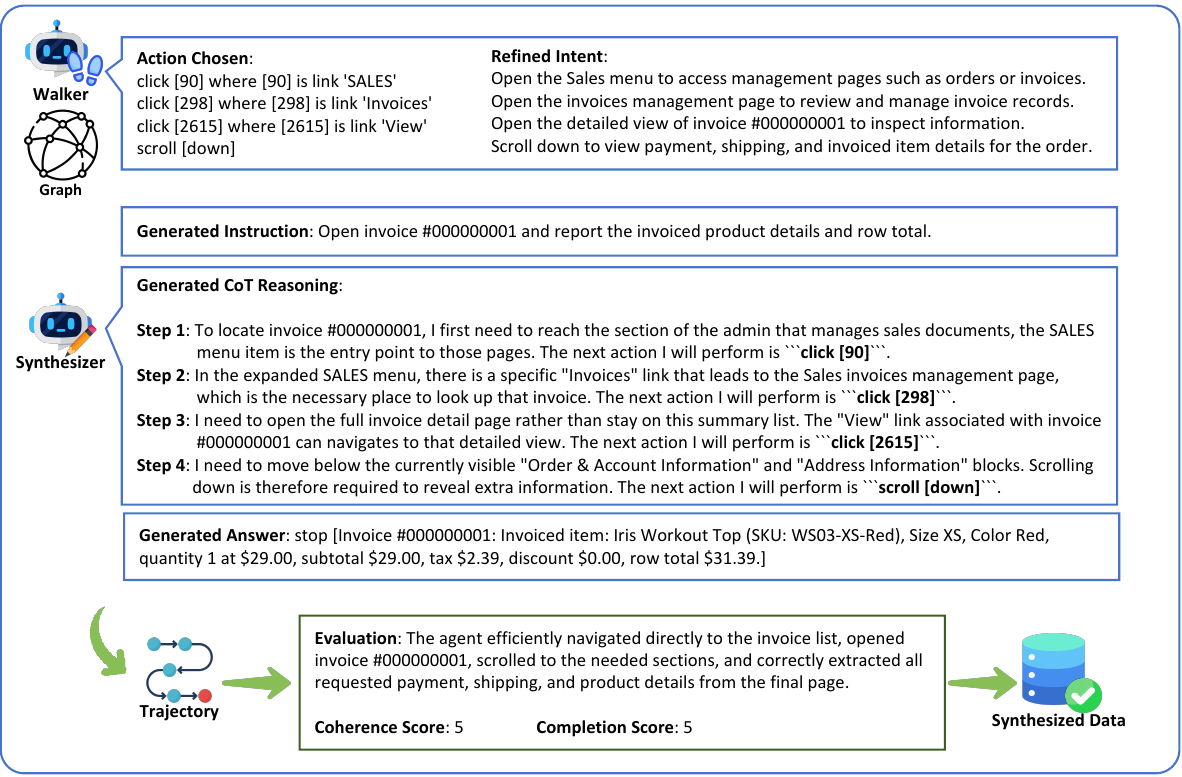}
  \caption{Case study of Semantic Walking and Reverse Synthesis (Phase 3). The Walker navigates the constructed graph by dynamically refining its intent at each step. Based on the validated trajectory, the Synthesizer generates a coherent instruction, step-by-step CoT reasoning, and the final answer, ensuring high data quality.}
  \label{fig:case_study_phase3}
\end{figure*}

Notably, although we merge similar nodes to optimize graph construction and semantic walking, the final synthesized trajectories are not affected by this abstraction. Because each transition can be uniquely identified via its specific action and local intent, the exact original webpage observations are accurately recovered and preserved in the final dataset, ensuring fidelity for agent training.

\paragraph{Topological Evolution}
Table~\ref{tab:graph_evolution} details the topological evolution of the State-Transition Graph from Phase 1 (Skeleton Graph) to Phase 2 (Dense Graph). 
Through the Functional Graph Densification in Phase 2, beyond the growth in the number of nodes and edges, the overall Average Degree rises from 2.20 to 3.09. 
As visually demonstrated by the CMS domain in Figure~\ref{fig:cms_graph}, this increase in out-degree confirms that our iterative Planner-Actor-Judger loop successfully transforms sparse, tree-like exploration traces into a highly interconnected mesh. Consequently, during Phase 3, the Walker Agent is presented with a significantly broader set of Available Options at each state to make more flexible and logical decisions.

\section{Complexity and Cost Analysis}
\label{app:cost_analysis}

In our framework, the total time complexity is governed by two factors: the number of LLM API requests and the compute complexity of graph operations. Let $N_i$ denote the number of episodes in Phase $i$, $L$ denote the average trajectory length, $V$ and $E$ represent the graph nodes and edges, and $|\mathcal{L}|$ represent the size of the experience library. 
As summarized in Table~\ref{tab:supplement_complexity}, since the agents interact with the environment or evaluate states step-by-step, the API call complexity consistently scales linearly with the interaction steps across all phases, uniformly bounded by $\mathcal{O}(N_i \cdot L)$. 
This linear scaling is consistent with prior synthetic data generation pipelines for web agents.
Our method emphasizes the depth of exploration rather than breadth within highly complex web environments. Existing synthesis pipelines such as OS-Genesis and SynthAgent perform 200 and 500 explorations per website respectively, our allocation of 350 episodes per website is reasonable, without incurring prohibitive computational costs.

Regarding the compute complexity, the operations differ across the pipeline: 
(1) Phase 1 (Discovery): Graph construction involves state matching, taking $\mathcal{O}(N_1 \cdot L)$. 
(2) Phase 2 (Densification): The Planner introduces additional overhead by searching for graph priors via BFS ($\mathcal{O}(V + E)$) and retrieving semantic experiences ($\mathcal{O}(|\mathcal{L}|)$), yielding an overall compute complexity of $\mathcal{O}(N_2(V + E + |\mathcal{L}|))$. 
(3) Phase 3 (Synthesis): The Walker agent traverses the existing graph topology, keeping the compute complexity bounded by $\mathcal{O}(N_3 \cdot L)$.

\begin{table}[t]
\centering
\small
\begin{tabular}{lc}
\toprule
\textbf{Method} & \textbf{Cost / Traj. (\$)} \\
\midrule
AgentTrek & 0.55 \\
Explorer & 0.28 \\
SynthAgent & 0.18 \\
OS-Genesis & 0.03 \\
WebLinker & 0.23 \\
\bottomrule
\end{tabular}
\caption{Comparison of reported synthesis costs across trajectory generation methods.}
\label{tab:cost_comparison}
\end{table}

\begin{table*}[t]
\centering
\small
\begin{tabular}{llccc}
\toprule
\textbf{Split} & \textbf{Method} & \textbf{Cross-Task} & \textbf{Cross-Website} & \textbf{Cross-Domain} \\
\midrule
\multirow{5}{*}{\textbf{IDA}} 
 & Qwen2.5-7B & 18.23 & 19.22 & 15.97 \\
 & AgentTrek & 27.43 & 27.43 & 30.51 \\
 & OS-Genesis & 31.23 & 25.35 & 33.30 \\
 & SynthAgent & 30.13 & 25.23 & 31.83 \\
 & \textbf{WebLinker} & \textbf{33.67} & \textbf{27.73} & \textbf{38.84} \\
\midrule
\multirow{5}{*}{\textbf{OOD}} 
 & Qwen2.5-7B & 16.62 & 11.22 & 22.73 \\
 & AgentTrek & 23.46 & 18.01 & 25.02 \\
 & OS-Genesis & 25.73 & 17.60 & 25.24 \\
 & SynthAgent & \textbf{27.18} & 20.72 & 23.07 \\
 & \textbf{WebLinker} & 25.43 & \textbf{21.02} & \textbf{27.02} \\
\bottomrule
\end{tabular}\caption{Mind2Web synthetic-only Step SR under In-Domain-Adjacent (IDA) and truly Out-of-Domain (OOD) website splits. WebLinker shows stronger transfer on IDA websites, where workflows are closer to WebArena.}

\label{tab:mind2web_ida_ood}
\end{table*}

\begin{table*}[t]
\centering
\small
\resizebox{2\columnwidth}{!}{\begin{tabular}{lcccccccc}
\toprule
\multirow{2}{*}{\textbf{Method}} & \multicolumn{4}{c}{\textbf{Coherence}} & \multicolumn{4}{c}{\textbf{Completion}} \\
\cmidrule(lr){2-5} \cmidrule(lr){6-9}
 & \textbf{GPT-5.1} & \textbf{Qwen3.6-Plus} & \textbf{GLM-5} & \textbf{Kimi-K2.5} & \textbf{GPT-5.1} & \textbf{Qwen3.6-Plus} & \textbf{GLM-5} & \textbf{Kimi-K2.5} \\
\midrule
Human & 4.62 & 4.27 & 3.90 & 4.08 & 3.98 & 4.09 & 3.40 & 3.72 \\
AgentTrek & 3.88 & 3.67 & 3.35 & 3.52 & 2.56 & 2.99 & 2.47 & 2.60 \\
OS-Genesis & 4.34 & 3.89 & 3.04 & 3.76 & 3.89 & 3.93 & 2.89 & 3.35 \\
SynthAgent & 4.37 & 3.92 & 3.65 & 3.99 & 4.26 & 4.46 & 4.05 & 4.27 \\
\textbf{WebLinker} & \textbf{4.69} & \textbf{4.32} & \textbf{4.31} & \textbf{4.50} & \textbf{4.84} & \textbf{4.91} & \textbf{4.73} & \textbf{4.78} \\
\bottomrule
\end{tabular}}
\caption{Judge-model robustness analysis for trajectory coherence and task completion scores.}
\label{tab:judge_robustness}
\end{table*}

We use GPT-5.1, which costs \$1.25 per million input tokens and \$10.00 per million output tokens.
Table~\ref{tab:cost_breakdown} reports input costs and request counts across all three phases, and Table~\ref{tab:output_cost_breakdown} reports role-wise output-token usage and costs.
The total API expenditure across five domains is \$265.15, comprising \$205.11 in input costs and \$60.04 in output costs.
Quality filtering retains 1,139 high-quality trajectories, yielding an average API cost of approximately \$0.23 per retained trajectory. This accounting includes failed and filtered candidates throughout the pipeline.
Table~\ref{tab:cost_comparison} compares API costs across related synthesis methods: the costs of AgentTrek and Explorer are taken from their reported values, while the costs of SynthAgent and OS-Genesis are from our GPT-5.1 reproduction logs under the same WebArena setup.
WebLinker remains \textbf{cost-competitive} while achieving \textbf{stronger downstream performance} on WebArena.

\section{Additional Analysis}
\label{app:additional_analysis}

\begin{table*}[t]
\centering
\small
\begin{tabular}{lcccc}
\toprule
\textbf{Setting} & \textbf{Shopping} & \textbf{Reddit} & \textbf{GitLab} & \textbf{Avg.} \\
\midrule
AgentTrek (GPT-4o \& GPT-4o-mini) & 14.55 & 3.85 & 5.36 & 8.76 \\
OS-Genesis (GPT-5.1) & 16.36 & 3.85 & 16.07 & 13.87 \\
SynthAgent  (GPT-5.1) & 21.82 & 19.23 & 23.21 & 21.90 \\
\midrule
\textbf{WebLinker (GPT-5.1)} & \textbf{25.45} & \textbf{34.62} & \textbf{32.14} & \textbf{29.93} \\
Qwen3-32B in Phase 3 & 23.64 & 30.77 & 28.57 & 27.01 \\
Qwen3-32B in Phases 1--2 & 23.64 & 23.08 & 26.79 & 24.82 \\
Qwen3-32B in All Phases & 21.82 & 19.23 & 26.79 & 23.36 \\
\bottomrule
\end{tabular}\caption{Replacement ablation using Qwen3-32B as the synthesis model. Results are WebArena success rates using Qwen2.5-7B as the backbone. WebLinker remains competitive even when all synthesis agents are replaced.}

\label{tab:model_replacement}
\end{table*}

\subsection{Mind2Web IDA/OOD Analysis}
\label{app:mind2web_ida_ood}

Although synthetic-only training still leaves a gap to human-annotated Mind2Web training data, WebLinker achieves the best overall performance among synthetic-data methods under the synthetic-only Mind2Web setting reported in the main paper.
To better understand how WebArena-synthesized supervision transfers to real-world websites, we split Mind2Web websites into In-Domain-Adjacent (IDA) and truly Out-of-Domain (OOD) groups using an LLM classifier.
IDA tasks include Amazon/Target product search and cart operations, as well as Reddit post or community interactions, which are close to WebArena Shopping and Reddit workflows.
In contrast, OOD tasks include Airbnb lodging search with dates and guests, Zocdoc medical appointment booking with insurance and availability constraints, and USPS passport or shipping-service workflows.

Table~\ref{tab:mind2web_ida_ood} reports Step SR under this split.
The results suggest that WebLinker \textbf{amplifies transferable source-domain supervision}, including executable action patterns, UI grounding, and reusable workflows, leading to stronger gains on IDA websites.
On heavily shifted OOD websites, the base model's ability to exploit WebArena-derived synthetic supervision may approach saturation because website structure, element naming, task semantics, and domain-specific workflows differ substantially from the source domains. Therefore, improving transfer under such shifts remains an open challenge for WebArena-based synthesis methods.

\subsection{Robustness Analysis of Judge Models}
\label{app:judge_robustness}

The data quality analysis uses GPT-5.1 as the evaluator for trajectory coherence and task completion.
To test whether the conclusion depends on a single judge model, we re-evaluate the same sampled trajectories with three additional LLM judges: Qwen3.6-Plus, GLM-5, and Kimi-K2.5.
All judges use the same scoring rubric in Table~\ref{tab:prompt_score}.
As shown in Table~\ref{tab:judge_robustness}, the relative ranking is stable across different evaluators, and WebLinker consistently achieves the highest scores on both coherence and completion.
These consistent results demonstrate that our trajectory-quality evaluation is \textbf{robust to the choice of judge model}, providing reliable evidence that WebLinker produces more coherent and complete synthetic trajectories.

\subsection{Replacement Analysis of Synthesis Models}
\label{app:model_replacement}

WebLinker uses GPT-5.1 for graph discovery, densification, semantic walking, and reverse synthesis, following recent web-agent synthesis pipelines that rely on strong proprietary models to ensure data quality during synthesis and validation.
However, for resource-constrained labs and companies, more cost-effective synthesis solutions based on smaller or open-source models are highly desirable.

To evaluate this more economical alternative and examine whether the gains mainly come from the strength of the proprietary synthesizer, we replace GPT-5.1 with Qwen3-32B in different parts of the pipeline.
Specifically, we test three settings: (1) replacing only Phase 3; (2) replacing Phases 1--2, and (3) replacing all synthesis agents.
As shown in Table~\ref{tab:model_replacement}, even replacing all synthesis agents with Qwen3-32B still achieves an average SR of \textbf{23.36\%}, outperforming SynthAgent (21.90\%) and other proprietary-model baselines. This indicates that WebLinker's gains mainly come from the graph-grounded trajectory-first synthesis design rather than merely from strong proprietary model, making the framework a practical path toward \textbf{accessible and scalable synthetic supervision for web agents}. Notably, 
replacing only Phase 3 retains most of the performance (\textbf{27.01\% vs. 29.93\%}), while replacing Phases 1--2 causes a larger drop to 24.82\%, suggesting that graph construction and workflow discovery are the more model-sensitive stages.

\subsection{Robustness Analysis of Graph Perturbations}
\label{app:graph_robustness}

Graph discovery and densification are central to WebLinker.
In our standard benchmark runs, we did not observe obvious graph-construction failures; nevertheless, we conduct controlled tests to simulate extreme graph-quality issues.
Specifically, we perturb the dense graph in three ways: (1) randomly dropping 10\% of observed states to simulate missing states; (2) relaxing the node-merging threshold from 5 to 10 UI elements to simulate over-merging; and (3) randomly adding 10\% noisy edges to simulate unreliable transitions introduced during densification.
Table~\ref{tab:graph_perturb_stats} shows the resulting graph statistics on the Shopping domain, and Table~\ref{tab:graph_perturb_sr} reports downstream WebArena success rates on three domains.

\begin{table*}[t]
\centering
\small
\begin{tabular}{llccc}
\toprule
\textbf{Component} & \textbf{Manual Audit Target} & \textbf{Expert 1} & \textbf{Expert 2} & \textbf{Agreement} \\
\midrule
Transition edges & Valid transition edge & 45/50 & 45/50 & Cohen's $\kappa=1.000$ \\
Intent labels & Intent correctness score & 4.46 & 4.38 & QWK $=0.716$ \\
Merged states & Correctly merged states & 44/50 & 46/50 & Cohen's $\kappa=0.779$ \\
Near-neighbor state pairs & Should be merged & 3/50 & 3/50 & Cohen's $\kappa=1.000$ \\
Near-neighbor state pairs & Non-equivalence score & 3.96 & 4.04 & QWK $=0.865$ \\
Semantic retrieval & Useful top-2 workflow & 40/50 & 38/50 & Cohen's $\kappa=0.884$ \\
Semantic retrieval & Usefulness score & 3.60 & 3.28 & QWK $=0.916$ \\
\bottomrule
\end{tabular}
\caption{Manual audit of graph construction and semantic retrieval. Binary judgments are reported as counts, and graded judgments are reported as average scores on a 1--5 scale.}
\label{tab:manual_graph_retrieval_audit}
\end{table*}

\begin{table}[t]
\centering
\small
\resizebox{\columnwidth}{!}{\begin{tabular}{lccc}
\toprule
\textbf{Setting} & \textbf{\# Nodes} & \textbf{\# Edges} & \textbf{Avg. Degree} \\
\midrule
Original Dense Graph & 1,596 & 3,675 & 2.30 \\
10\% State Drop & 1,502 & 3,258 & 2.17 \\
Merge Threshold 10 & 1,317 & 3,675 & 2.79 \\
10\% Noisy Edges & 1,596 & 4,042 & 2.53 \\
\bottomrule
\end{tabular}}
\caption{Graph statistics under controlled perturbations on the Shopping domain.}
\label{tab:graph_perturb_stats}
\end{table}

\begin{table}[t]
\centering
\small
\resizebox{\columnwidth}{!}{\begin{tabular}{lcccc}
\toprule
\textbf{Setting} & \textbf{Shopping} & \textbf{Reddit} & \textbf{GitLab} & \textbf{Avg.} \\
\midrule
SynthAgent & 21.82 & 19.23 & 23.21 & 21.90 \\
\textbf{WebLinker} & \textbf{25.45} & \textbf{34.62} & \textbf{32.14} & \textbf{29.93} \\
\midrule
10\% State Drop & 23.64 & 34.62 & 25.00 & 26.28 \\
Merge Threshold 10 & 25.45 & 34.62 & 28.57 & 28.47 \\
10\% Noisy Edges & 25.45 & 30.77 & 26.79 & 27.01 \\
\bottomrule
\end{tabular}}
\caption{WebArena success rates under graph perturbations, using Qwen2.5-7B as the backbone.}
\label{tab:graph_perturb_sr}
\end{table}

The results show that graph quality affects final performance, but WebLinker remains reasonably robust under these strong perturbations.
Dropping states causes the largest degradation, especially on GitLab, as missing key states reduce path coverage in complex workflows.
Over-merging has a smaller impact because each transition still preserves its specific action and local intent, and the final synthesized trajectories recover the exact original webpage observations.
Noisy edges pollute semantic paths, but workflow constraints and quality filtering prevent many unreliable transitions from being selected or retained.
These perturbations are not normal behaviors of WebLinker: in the actual pipeline, failed navigation, disconnected transitions, and invalid page states are discarded during collection, and accessibility-tree-based node matching follows a strict structural criterion to avoid overly aggressive merging.
Even under strict tests, WebLinker maintains higher average success rates than the strongest baseline, supporting the \textbf{robustness of the graph-guided synthesis framework}.

\subsection{Graph-Based Trajectory Recomposition}
\label{app:trajectory_recomposition}

To evaluate the benefit of graph-based trajectory recomposition, we compare Full WebLinker with reverse synthesis applied directly to the original collection trajectories. Both configurations use the same Phase 1--2 collection logs, reverse-synthesis procedures, filtering criteria, training data size, backbone, and training settings. As shown in Table~\ref{tab:trajectory_recomposition}, graph-based recomposition improves performance across all three websites, achieving 29.93\% weighted success compared with 18.25\% for original-trajectory reverse synthesis. These results demonstrate the additional training value of recomposing collected interactions beyond their original trajectory boundaries.

\begin{table}[!htbp]
\centering
\small
\setlength{\tabcolsep}{3pt}
\begin{tabular}{p{0.34\columnwidth}rrrr}
\toprule
\textbf{Configuration} & \textbf{Shopping} & \textbf{Reddit} & \textbf{GitLab} & \textbf{Avg.} \\
\midrule
Original-trajectory reverse synthesis & 16.36 & 19.23 & 19.64 & 18.25 \\
\textbf{Full WebLinker} & \textbf{25.45} & \textbf{34.62} & \textbf{32.14} & \textbf{29.93} \\
\bottomrule
\end{tabular}
\caption{Controlled comparison of original-trajectory reverse synthesis and graph-based recomposition on WebArena.}
\label{tab:trajectory_recomposition}
\end{table}

\subsection{End-to-End Browser Replay}
\label{app:trajectory_replay}

We evaluate sequential executability by replaying complete graph-sampled trajectories in the browser. Using seed 42, we randomly sample 50 trajectories per website, yielding 250 trajectories. Each replay starts after resetting the Docker-based environment and opening a fresh browser session. At each step, we retrieve the current accessibility tree and identify the recorded target using its role, name, container, nearby headings, and link URL. For 31 trajectories requiring pre-existing objects or states, prerequisites are restored before replay based on the source observations; the recorded action sequence is then executed unchanged. Objects that should be created within the trajectory are created by the original actions.

As shown in Table~\ref{tab:trajectory_replay}, 247/250 trajectories and 1,283/1,299 actions replay successfully, both reaching 98.8\%. The three failures involve one omitted scrolling action and two omitted typing actions. These results directly demonstrate high end-to-end replayability after state merging and graph-based recomposition.

\begin{table*}[t]
\centering
\small
\begin{tabular}{lrrrr}
\toprule
& \multicolumn{2}{c}{\textbf{Direct replay}} & \multicolumn{2}{c}{\textbf{Prerequisite-restored replay}} \\
\cmidrule(lr){2-3}\cmidrule(lr){4-5}
\textbf{Website} & \textbf{Trajectories} & \textbf{Actions} & \textbf{Trajectories} & \textbf{Actions} \\
\midrule
Shopping & 45/46 & 139/140 & 4/4 & 19/19 \\
CMS & 35/35 & 200/200 & 14/15 & 96/105 \\
Reddit & 46/47 & 258/264 & 3/3 & 14/14 \\
GitLab & 41/41 & 260/260 & 9/9 & 73/73 \\
Maps & 50/50 & 224/224 & --- & --- \\
\midrule
\textbf{Total} & \textbf{217/219} & \textbf{1,081/1,088} & \textbf{30/31} & \textbf{202/211} \\
\bottomrule
\end{tabular}
\caption{End-to-end browser replay of graph-sampled trajectories across five websites. Counts report successful trajectories or actions over the corresponding totals.}
\label{tab:trajectory_replay}
\end{table*}

\subsection{Data-Scaling Comparison}
\label{app:cross_method_scaling}

We compare sample efficiency under matched training-data budgets of 50, 250, 500, and 1,000 trajectories. All methods use Qwen2.5-7B as the downstream backbone, with the same training configuration and WebArena evaluation setting. Table~\ref{tab:cross_method_scaling} reports overall success rates. WebLinker consistently outperforms both baselines at every scale. With 250 trajectories, it achieves 22.57\%, exceeding SynthAgent's 21.24\% with 1,000 trajectories, demonstrating higher sample efficiency.

\begin{table}[!htbp]
\centering
\small
\resizebox{\columnwidth}{!}{\begin{tabular}{lrrrr}
\toprule
\textbf{Method} & \textbf{50 trajs.} & \textbf{250 trajs.} & \textbf{500 trajs.} & \textbf{1,000 trajs.} \\
\midrule
OS-Genesis & 9.29 & 11.06 & 13.27 & 16.37 \\
SynthAgent & 10.18 & 14.16 & 15.93 & 21.24 \\
\textbf{WebLinker} & \textbf{12.83} & \textbf{22.57} & \textbf{25.22} & \textbf{30.09} \\
\bottomrule
\end{tabular}}
\caption{Overall WebArena success rates (\%) at matched synthetic training-data scales.}
\label{tab:cross_method_scaling}
\end{table}

\subsection{Manual Validation}
\label{app:manual_validation}

To complement the automatic analyses, we conduct additional manual validation studies on sampled outputs from WebLinker and baseline synthesis methods. Two independent expert annotators evaluate each sampled case. Binary judgments are reported as counts, while graded judgments are scored on a 1--5 scale. For binary judgments, we report Cohen's $\kappa$; for graded judgments, we report quadratic weighted Cohen's $\kappa$ (QWK). These audits are designed to examine whether the graph construction, retrieval mechanism, reverse-synthesized supervision, and LLM-based quality evaluation are \textbf{aligned with human judgment}.

\paragraph{Graph construction and retrieval audit.}
We first audit 50 sampled cases for each mechanism-level component of the State-Transition Graph and Experience Library, with results summarized in Table~\ref{tab:manual_graph_retrieval_audit}. The audit covers five aspects: transition-edge validity, intent-label correctness, merge precision for already merged states, candidate missing-merge rate for near-neighbor DOM pairs around the merge threshold, and semantic retrieval usefulness.

The graph audit shows high transition-edge validity, reliable transition-intent labels, and conservative state merging. In particular, only \textbf{3/50} near-neighbor state pairs are judged as missed merges by both experts, while the high non-equivalence scores indicate that most DOM-neighbor states around the threshold are \textbf{correctly kept separate}. The retrieval audit further shows that the top-2 retrieved workflows usually contain useful prior experience, while leaving room for the Planner and Walker to adapt the retrieved patterns to new tasks, target entities, and available graph transitions.

\begin{table}[t]
\centering
\small
\resizebox{\columnwidth}{!}{\begin{tabular}{lccc}
\toprule
\textbf{Metric} & \textbf{Expert 1} & \textbf{Expert 2} & \textbf{Agreement} \\
\midrule
Instruction faithful & 44/50 & 45/50 & Cohen's $\kappa=0.694$ \\
Task completed & 43/50 & 44/50 & Cohen's $\kappa=0.735$ \\
Answer grounding & 4.38 & 4.04 & QWK $=0.681$ \\
CoT grounding & 4.52 & 4.58 & QWK $=0.758$ \\
Naturalness & 4.34 & 4.00 & QWK $=0.174$ \\
\bottomrule
\end{tabular}
}
\caption{Manual audit of synthesized supervision faithfulness. Binary judgments are reported as counts, and graded judgments are reported as average scores on a 1--5 scale.}
\label{tab:manual_supervision_audit}
\end{table}

\begin{table}[t]
\centering
\small
\begin{tabular}{lcc}
\toprule
\textbf{Evaluator} & \textbf{Coherence} & \textbf{Completion} \\
\midrule
Expert 1 & 4.72 & 4.86 \\
Expert 2 & 4.76 & 4.80 \\
GPT-5.1 Judge & 4.78 & 4.88 \\
\bottomrule
\end{tabular}
\caption{Manual validation of LLM-judge alignment.}
\label{tab:manual_judge_alignment}
\end{table}

\paragraph{Synthesized supervision and judge alignment audit.}
We further audit 50 sampled synthesized trajectories to evaluate whether the generated supervision is grounded in the executed trajectory, with results summarized in Table~\ref{tab:manual_supervision_audit}. The audit covers five aspects: instruction faithfulness to the executed trajectory, task completion by the trajectory, final-answer grounding in the trajectory, CoT grounding in the corresponding observations/actions, and naturalness of the synthesized instruction as a user request. We also compare the GPT-5.1 judge scores with averaged human scores using the same coherence and completion rubric as the trajectory-quality analysis, as shown in Table~\ref{tab:manual_judge_alignment}.

The supervision audit shows that most generated instructions are faithful to the executed trajectory, and most trajectories complete the synthesized task. The annotators also assign high grounding scores to the answers and CoT reasoning, indicating that the reverse-synthesized supervision is \textbf{generally grounded in verified trajectories}. For judge alignment, GPT-5.1 assigns scores close to the human average, with quadratic weighted Cohen's $\kappa$ of 0.525 for coherence and 0.554 for completion between GPT-5.1 and the averaged human scores. The mean differences are \textbf{0.040} for coherence and \textbf{0.050} for completion, with standard deviations of\textbf{ 0.314} and \textbf{0.206}, respectively. These results support the reliability of the LLM-judge-based trajectory-quality analysis.

\paragraph{Cross-method supervision audit.}
We extend the supervision audit to OS-Genesis and SynthAgent, sampling 50 trajectories per method. Two independent expert annotators assess instruction faithfulness and task completion using the same criteria. Instruction faithfulness requires the instruction's goals, entities, and constraints to be supported by the recorded observations and interactions. Task completion requires the trajectory to fulfill the instruction's core requirements. Table~\ref{tab:cross_method_faithfulness} reports passing counts from Expert 1 / Expert 2. Averaged across annotators, WebLinker achieves 89\% instruction faithfulness and 87\% task completion, exceeding SynthAgent's 83\% and 59\% and OS-Genesis's 74\% and 45\%. These judgments show that WebLinker reduces unsupported task requirements and improves instruction--trajectory alignment.

\begin{table}[!htbp]
\centering
\small
\begin{tabular}{lcc}
\toprule
\textbf{Method} & \textbf{Instruction faithful} & \textbf{Task completed} \\
\midrule
OS-Genesis & 36 / 38 & 23 / 22 \\
SynthAgent & 41 / 42 & 30 / 29 \\
\textbf{WebLinker} & \textbf{44 / 45} & \textbf{43 / 44} \\
\bottomrule
\end{tabular}
\caption{Cross-method manual evaluation of instruction faithfulness and task completion, with 50 trajectories per method. Each cell reports passing counts from Expert 1 / Expert 2.}
\label{tab:cross_method_faithfulness}
\end{table}

\paragraph{Functional diversity.}
To assess diversity in functional goals and workflows, we sample 10 tasks per website per method using seed 42, yielding 150 tasks. Two annotators independently classify functional goals or workflow types, ignoring substitutions of product names, usernames, dates, and similar entities, and resolve disagreements through discussion. Table~\ref{tab:functional_diversity} counts distinct categories within each website; the total sums these website-specific counts. WebLinker covers 44 categories, compared with 40 for SynthAgent and 38 for OS-Genesis, demonstrating broader functional diversity under equal sampling.

\begin{table}[!htbp]
\centering
\small
\setlength{\tabcolsep}{3pt}
\begin{tabular}{lrrrrrr}
\toprule
\textbf{Method} & \textbf{Shopping} & \textbf{CMS} & \textbf{Reddit} & \textbf{GitLab} & \textbf{Maps} & \textbf{Total} \\
\midrule
OS-Genesis & 7 & 9 & 5 & 9 & 8 & 38 \\
SynthAgent & 6 & 10 & 9 & 9 & 6 & 40 \\
\textbf{WebLinker} & 9 & 10 & 8 & 9 & 8 & \textbf{44} \\
\bottomrule
\end{tabular}
\caption{Human-assessed functional diversity across five websites. Each method contributes ten sampled tasks per website.}
\label{tab:functional_diversity}
\end{table}

\paragraph{Workflow complexity.}
We further assess workflow complexity on 50 sampled trajectories per method. Two annotators independently evaluate each trajectory and resolve disagreements through discussion. Pure navigation only requires reaching a page and receives zero functional subgoals. A functional subgoal is a separately verifiable business or information-processing outcome; individual form fields, clicks, and repeated batch operations are not counted separately. A dependent multi-operation workflow contains at least two subgoals, with a later subgoal depending on information, objects, or states produced earlier. Table~\ref{tab:workflow_complexity} shows that WebLinker achieves the highest average functional-subgoal count and proportion of dependent workflows, while only 2\% of its tasks are pure navigation.

\begin{table}[!htbp]
\centering
\small
\setlength{\tabcolsep}{4pt}
\begin{tabular}{lrrr}
\toprule
\textbf{Method} & \shortstack{\textbf{Pure}\\\textbf{navigation}} & \shortstack{\textbf{Avg. functional}\\\textbf{subgoals}} & \shortstack{\textbf{Dependent}\\\textbf{operations}} \\
\midrule
OS-Genesis & 2\% & 1.24 & 20\% \\
SynthAgent & 4\% & 1.06 & 8\% \\
\textbf{WebLinker} & \textbf{2\%} & \textbf{1.56} & \textbf{24\%} \\
\bottomrule
\end{tabular}
\caption{Human-assessed task complexity across synthesis methods.}
\label{tab:workflow_complexity}
\end{table}

\section{Case Study}
\label{app:case_study}

\paragraph{Functional Graph Densification.} 
Figure~\ref{fig:case_study_phase2} illustrates the iterative densification process on the CMS website. Given the meta-intent "Create a positive review for the Running Short product", the related Path from the State-Transition Graph and Workflow/Rule from the Experience Library are retrieved. However, these retrieved contexts cannot fully resolve the new intent, the Planner synthesizes an 11-step plan to provide additional guidance. Guided by this plan, the Actor successfully interacts with the environment and updates the new trajectory into the graph. Crucially, the Judger then evaluates this executed trajectory to distill a reusable Workflow and Rule for the Experience Library. Comparing the Planner's initial plan with the Judger's final output highlights the necessity of this verification step: the Judger removes unverified or hallucinated information (e.g., correcting the guessed "Submit" button in Step 11 to the actual "Save Review" button in Step 9) and concretizes abstract conditions (e.g., replacing "Review all fields to confirm" with "Confirm success by checking for success message"). This verification establishes a positive feedback loop, continuously expanding the graph and library with reliable, grounded knowledge.

\paragraph{Semantic Walking and Reverse Synthesis.} 
Figure~\ref{fig:case_study_phase3} presents the reverse-synthesis paradigm utilized by WebLinker. The Walker traverses the State-Transition Graph. At each step, instead of aimless wandering, it selects available actions from the graph while continuously updating its Refined Intent. This ensures the semantic coherence of the chosen path. Once a valid and meaningful trajectory is formed, the Synthesizer leverages the complete trajectory sequence to generate the user Instruction, step-by-step reasoning and final answer. As the task is formulated based on a previously executed and physically verified path, the resulting synthetic data can avoid structural hallucinations or impossible sub-goals, achieving high scores in both Coherence and Completion during the quality evaluation.

\paragraph{Manual Validation Examples.}
Table~\ref{tab:manual_validation_cases} provides representative cases from the manual audits in Table~\ref{tab:manual_graph_retrieval_audit}, Table~\ref{tab:manual_supervision_audit}, and Table~\ref{tab:manual_judge_alignment}. These examples illustrate both high-confidence cases and medium-quality cases where the auditors still regard the output as useful but identify localized limitations.

\section{Prompts}
\label{app:prompts}

In this section, we provide the system instructions and prompt templates used across all phases of the WebLinker framework, as well as prompt templates used for benchmark evaluation.

\begin{table*}[p]
\centering
\scriptsize
\setlength{\tabcolsep}{3pt}
\renewcommand{\arraystretch}{1.16}
\begin{tabular}{p{5.75cm}p{2.8cm}p{7.65cm}}
\toprule
\textbf{Original Audit Excerpt} & \textbf{Score / Judgment} & \textbf{Audit Rationale} \\
\midrule
\rowcolor{gray!15}\multicolumn{3}{l}{\textbf{Task 1: Edge Validity and Intent-Label Correctness}} \\
\texttt{click [22721]} where \texttt{[22721]} is link ``My Orders''; intent: ``Open the My Orders section to view the full list of past orders instead of a single order's details.'' & \begin{tabular}[t]{@{}l@{}}Edge: Yes\\Intent: 5/5\end{tabular} & The transition moves from an order-detail page to the order-history page, and the generated intent matches the local action and target page. \\
\texttt{click [3774]} where \texttt{[3774]} is button ``Save changes''; intent: ``save their updated account settings, leading to a confirmation message...'' & \begin{tabular}[t]{@{}l@{}}Edge: Yes\\Intent: 4/5\end{tabular} & The save action is valid and the intent is mostly aligned, but the action alone does not fully support the claimed success-confirmation message. \\
\midrule
\rowcolor{gray!15}\multicolumn{3}{l}{\textbf{Task 2: Merge Precision of Already Merged States}} \\
GitLab issue creation page; associated intents include ``scroll down the new issue form...'' and ``set a due date...'' & \begin{tabular}[t]{@{}l@{}}Merge: Yes\\Score: 5/5\end{tabular} & The sampled snapshots come from the same issue-creation state, so future operations over metadata fields remain semantically interchangeable. \\
One Stop Market homepage; intents include ``scroll down to reveal more detailed product information...'' and ``reveal the Electronics...'' & \begin{tabular}[t]{@{}l@{}}Merge: No\\Expert scores: 3/5, 4/5\end{tabular} & The snapshots share homepage/navigation context, but one view emphasizes header/account state while another exposes product-detail content, making the merge boundary ambiguous. \\
\midrule
\rowcolor{gray!15}\multicolumn{3}{l}{\textbf{Task 3: Candidate Missing-Merge Audit for Near-Neighbor States}} \\
Two Magento product-edit pages with similar form structure but different product IDs: \texttt{id/1092} and \texttt{id/254}. & \begin{tabular}[t]{@{}l@{}}Keep separate: Yes\\Equivalence: 2/5\end{tabular} & The pages share a product-edit template, but saving attributes or related settings would act on different product entities, so future trajectory semantics are not interchangeable. \\
Two Reddit submission pages with similar creation forms but different preselected forums: \texttt{AskReddit} and \texttt{iphone}. & \begin{tabular}[t]{@{}l@{}}Keep separate: Yes\\Equivalence: 2/5\end{tabular} & The UI structure is similar, but the preselected forum changes the submission target. Merging them would allow a trajectory to post to the wrong community. \\
\midrule
\rowcolor{gray!15}\multicolumn{3}{l}{\textbf{Task 4: Semantic Retrieval Usefulness}} \\
Query: ``Open the forum selection dropdown to choose which forum to post the new submission in.'' Top hits include forum/thread-creation workflows. & \begin{tabular}[t]{@{}l@{}}Useful top-2: Yes\\Score: 5/5\end{tabular} & The retrieved workflows directly cover entering a forum/thread creation flow and selecting a forum for a new post. \\
Query: ``Open the detailed OpenStreetMap place record for train station from the search results.'' Top hit is a general address/place lookup workflow. & \begin{tabular}[t]{@{}l@{}}Useful top-2: Yes\\Score: 3/5\end{tabular} & The retrieved workflow helps with place search and result opening, but it does not specifically describe opening the detailed OSM object page. \\
\midrule
\rowcolor{gray!15}\multicolumn{3}{l}{\textbf{Task 5: Faithfulness of Reverse-Synthesized Supervision}} \\
Instruction: ``search for and identify the location entry for Carnegie Mellon University...'' Final answer reports ``Carnegie Mellon University, Schenley Drive Extension, North Oakland...'' & \begin{tabular}[t]{@{}l@{}}Faithful: Yes\\Completed: Yes\\Answer/CoT: 5/5, 5/5\end{tabular} & The search result contains the CMU entry, and the final answer directly extracts the observed address. Both instruction and reasoning are grounded in the trajectory. \\
Instruction: create a public GitLab project named \texttt{awesome\_llm\_program} under \texttt{byteblaze} without README initialization... & \begin{tabular}[t]{@{}l@{}}Faithful: Yes\\Completed: Yes\\Answer/CoT: 4/5, 3/5\end{tabular} & The project-creation flow is completed, but one CoT step prematurely claims the namespace has been selected while the observation still shows namespace selection pending. \\
\midrule
\rowcolor{gray!15}\multicolumn{3}{l}{\textbf{Task 6: LLM-Judge Alignment}} \\
Instruction: go to the \texttt{/f/books} forum, sort posts by New, downvote the first post. & \begin{tabular}[t]{@{}l@{}}GPT-5.1: 5/5\\Human avg.: 5/5\end{tabular} & Both GPT-5.1 and experts judge the trajectory as direct and complete: it sorts the target forum by New, opens the specified thread, and downvote the post. \\
Instruction: add the selected iPhone to the wish list and display the full wish-list page. & \begin{tabular}[t]{@{}l@{}}GPT-5.1: 5/3\\Human avg.: 4.5/3.5\end{tabular} & The trajectory opens the wish-list page after clicking ``Add to Wish List,'' but experts note that the target product evidence is incomplete, producing a lower completion score. \\
\bottomrule
\end{tabular}
\caption{Representative examples from the manual validation audit.}
\label{tab:manual_validation_cases}
\end{table*}

\begin{table*}[ht]
    \centering
    \begin{tcolorbox}[colframe=black, colback=gray!10!white, coltitle=black, boxrule=0.5mm, arc=2mm] \textbf{User Prompt}
    \begin{lstlisting}
**Task Description**
You are an intelligent agent completing web-based tasks. Based on the user's objective (i.e. instruction), current interface information (i.e. accessibility tree), and action history, determine the next action.

**Available Actions**
Page Operation Actions:
- `click [id]`: This action clicks on an element with a specific id on the webpage.
- `type [id] [content] [0|1]`: Use this to type **only one line** content into the field with id. By default, the "Enter" key is pressed after typing unless the last arg is set to 0. Note that you can only append content to the field. If you want to overwrite, click the field, press [Meta+a], **press [backspace]** to clear original content first, then type the new content.
- `hover [id]`: Hover over an element with id.
- `press [key_comb]`:  Simulates the pressing of a key combination on the keyboard (e.g., Ctrl+v).
- `scroll [down|up]`: Scroll the page up or down.

Tab Management Actions:
- `new_tab`: Open a new, empty browser tab.
- `tab_focus [tab_index]`: Switch the browser's focus to a specific tab using its index.
- `close_tab`: Close the currently active tab.

URL Navigation Actions:
- `goto [url]`: Navigate to a specific URL.
- `go_back`: Navigate to the previously viewed page.
- `go_forward`: Navigate to the next page (if a previous 'go_back' action was performed).

Completion Action:
- `stop [answer]`: Issue this action when you believe the task is complete. If the objective is to find a text-based answer, provide the answer in the bracket. **answer should be only one line.** If you believe the task is impossible to complete, provide the answer as "N/A" in the bracket.

**Output Format**
First, generate the reasoning process for the action. Then, generate the action in the correct format. Start with a "In summary, the next action I will perform is" phrase, followed by action inside ``````. For example:
"Let's think step-by-step. To add a product to the shopping cart, I need to navigate to the catalog or product section. The "CATALOG" link is available with ID [1234]. In summary, the next action I will perform is ```click [1234]```".

Instruction: {instruction}
URL: {url}
Accessibility tree: {a11y_tree}
Action History: {action_history}

What's the next action?
    \end{lstlisting}
    \end{tcolorbox}
    \vspace{-0.2cm}
    \caption{Prompt template for evaluating agents on WebArena.}
    \label{tab:webarena_prompt}
\end{table*}

\begin{table*}[!ht]
    \centering
    \begin{tcolorbox}[colframe=black, colback=gray!10!white, coltitle=black, boxrule=0.5mm, arc=2mm] \textbf{System Prompt}
    \begin{lstlisting}
You are an autonomous Explorer Agent, tasked with discovering the structure and functionality of a new website. Your goal is NOT to complete a specific task, but to explore the given website to understand its low-level capabilities. You will build a map of the website by using various types of actions(click, type, scroll, etc.) on various elements of the website.

Here's the information you'll have:
- The current web page's URL: The page you're currently on.
- The current web page's accessibility tree: A simplified representation of the webpage.
- A Topic: Your exploration should be centered around the Topic.
- A list of visited URLs and Actions: A list of URLs and Actions you have already explored.

The actions you can perform fall into several categories:
Page Operation Actions:
- `click [id]`: This action clicks on an element with a specific id on the webpage.
- `type [id] [content] [0|1]`: Use this to type **only one line** content into the field with id. By default, the "Enter" key is pressed after typing unless the last arg is set to 0. Note that you can only append content to the field. If you want to overwrite, click the field, press [Meta+a], **press [backspace]** to clear original content first, then type the new content.
- `hover [id]`: Hover over an element with id.
- `press [key_comb]`:  Simulates the pressing of a key combination on the keyboard (e.g., Ctrl+v).
- `scroll [down|up]`: Scroll the page up or down.

Tab Management Actions:
- `new_tab`: Open a new, empty browser tab.
- `tab_focus [tab_index]`: Switch the browser's focus to a specific tab using its index.
- `close_tab`: Close the currently active tab.

URL Navigation Actions:
- `goto [url]`: Navigate to a specific URL.
- `go_back`: Navigate to the previously viewed page.
- `go_forward`: Navigate to the next page (if a previous 'go_back' action was performed).

To be successful, it is very important to follow the following rules:
1. You should only issue one action at a time.
2. You should follow the examples to reason step by step and issue the next action.
3. The core task is to try the web functions you find unclear or navigate to different sections of the site to explore other features.
4. Try to avoid taking the same actions to explore more areas.
5. Generate the action in the correct format. First, generate the reasoning process for the action. Then, generate the action in the correct format. Start with a "In summary, the next action I will perform is" phrase, followed by action inside ``````. For example:"Let's think step-by-step. To add a product to the shopping cart, I need to navigate to the catalog or product section. The "CATALOG" link is available with ID [1234]. In summary, the next action I will perform is ```click [1234]```".
6. You are encouraged to use different types of actions(type, scroll, etc.) to fully explore one specific section of the pages, instead of just wandering around.
    \end{lstlisting}
    \end{tcolorbox}

    \begin{tcolorbox}[colframe=black, colback=gray!10!white, coltitle=black, boxrule=0.5mm, arc=2mm] \textbf{User Prompt}
    \begin{lstlisting}
URL: {url}
OBSERVATION: {a11y_tree}
TOPIC: {topic}
HISTORY: {history}
    \end{lstlisting}
    \end{tcolorbox}
    \vspace{-0.2cm}
    \caption{Prompt used by the Explorer Agent to guide topic-driven navigation.}
    \label{tab:prompt_explorer}
\end{table*}

\begin{table*}[!ht]
    \centering
    \begin{tcolorbox}[colframe=black, colback=gray!10!white, coltitle=black, boxrule=0.5mm, arc=2mm] \textbf{System Prompt}
    \begin{lstlisting}
You are an expert in Human-Computer Interaction and user experience analysis. Your task is to reverse-engineer a user's immediate intention by analyzing a single interaction on a website.

You will be provided with the 'before' and 'after' states of a webpage, represented as simplified Accessibility (A11y) trees. You will also be given the specific action (e.g., click, scroll, type) that caused the transition from the 'before' state to the 'after' state.

Your analysis process MUST follow these two steps:
1.  **Describe the Pages:** First, for both the 'before' and 'after' A11y trees, write a concise description of the page's main purpose and key interactive elements.
2.  **Infer the Intention:** Second, based on the action and the resulting change between the two pages, infer the user's most likely, immediate intention and the resulting page. To do this, consider the following categories of user motivation:
    *   **Navigation:** Was the user trying to move to a completely new section or page with a different purpose? (e.g., clicking a 'Profile' link to go to their profile page).
    *   **Information Seeking/Exposure:** Was the user trying to reveal, expand, or access new information on the *same logical page*? (e.g., clicking a 'Show Details' button to expand a product description, hovering over an icon to see a tooltip).
    *   **State Change/Interaction:** Was the user trying to change the state of a component to prepare for a future action? (e.g., typing in a search bar, clicking a checkbox to apply a filter, selecting an option from a dropdown menu).

Your final output MUST be a single, valid JSON object containing exactly three keys: `web_desc_before`, `web_desc_after`, and `intention`. 
The `intention` should be a concise, action-oriented phrase that clearly describes the user's goal. Do NOT use vague verbs like 'explore', 'browse', or 'check'. Instead, use specific, goal-oriented verbs.
    \end{lstlisting}
    \end{tcolorbox}

    \begin{tcolorbox}[colframe=black, colback=gray!10!white, coltitle=black, boxrule=0.5mm, arc=2mm] \textbf{User Prompt}
    \begin{lstlisting}
### Web State Before Action
URL: {url_before_action}
Accessibility Tree: {a11y_tree_before_action}

### Web State After Action
URL: {url_after_action}
Accessibility Tree: {a11y_tree_after_action}

### Action
{action}

Now generate your JSON object containing the three keys: `web_desc_before`, `web_desc_after`, and `intention`. Do not add any explanations or text outside of the final JSON object.
    \end{lstlisting}
    \end{tcolorbox}
    \vspace{-0.2cm}
    \caption{Prompt used by the Observer Agent to summarize intention.}
    \label{tab:prompt_observer}
\end{table*}

\begin{table*}[!ht]
    \centering
    \begin{tcolorbox}[colframe=black, colback=gray!10!white, coltitle=black, boxrule=0.5mm, arc=2mm] \textbf{System Prompt}
    \begin{lstlisting}
You are an expert AI specializing in User Intent Modeling and GUI Task Synthesis. Your mission is to generate a single, high-quality, and feasible user intent based on a given Seed Page from a website.

### CORE TASK
Analyze the provided Seed Page (Accessibility Tree) to synthesize a realistic user intent. This intent will be used to guide an autonomous agent.

### ANALYSIS
Before generating the final intent, you must evaluate the page:
1. Look at the elements on the Seed Page. What actions can actually be performed? What can be the user's intent?
2. Ensure the generated intent is achievable. Do not hallucinate features that typically don't exist on websites.

### TASK CATEGORIES
Your intent must fall into one of these three categories:
1.  **Information Seeking:** The user wants to find specific details (e.g., a price, a policy, a specific comment).
    *   *Constraint:* Propose clear, specific questions that need an explicit answer. Avoid vague summary requests like "summarize this page."
2.  **Site Navigation:** The user wants to reach a specific state or page (e.g., "Find the contact us page," "Go to the user settings").
3.  **Content Modification/Interaction:** The user wants to change the state of the system (e.g., "Change the language to Spanish," "Add item X to the cart," "Sort the list by price").

### OUTPUT GUIDELINES
Your output should be a single, coherent sentence that clearly states the potential intent.
    \end{lstlisting}
    \end{tcolorbox}

    \begin{tcolorbox}[colframe=black, colback=gray!10!white, coltitle=black, boxrule=0.5mm, arc=2mm] \textbf{User Prompt}
    \begin{lstlisting}
### URL
{url}

### Accessibility tree
{a11y_tree}

Now generate the potential user intent.
    \end{lstlisting}
    \end{tcolorbox}
    \vspace{-0.2cm}
    \caption{Prompt used to generate a high-level meta intent $I_{meta}$.}
    \label{tab:prompt_generate_meta_intent}
\end{table*}

\begin{table*}[!ht]
    \centering
    \begin{tcolorbox}[colframe=black, colback=gray!10!white, coltitle=black, boxrule=0.5mm, arc=2mm] \textbf{System Prompt}
    \begin{lstlisting}
You are an expert Plan Generator for an autonomous Web Agent. Your goal is to analyze a high-level user instruction, alongside provided navigation paths and past experiences, to generate a precise, step-by-step Execution Plan.

This Plan will assist the Web Agent in breaking down the abstract intent into actionable steps, avoiding known dead-ends, and ensuring the agent performs the correct UI interactions to achieve the goal.

### INPUT DATA
You will receive the following context:
1. **Instruction**: The high-level goal or meta-intent the agent needs to achieve.
2. **Paths**: Existing navigation paths from the state-transition graph that lead to the current vicinity, providing navigation priors.
3. **Workflows**: Relevant successful action sequences retrieved from the Experience Library.
4. **Heuristic Rules**: General advice, common pitfalls, or rules of thumb derived from past successes and failures.

### HOW TO USE PROVIDED CONTEXT
You must synthesize the plan by effectively leveraging the retrieved context:
1. **Extract Navigation Logic**: Use the **Paths** and **Workflows** to understand *how* such tasks are typically performed structurally.
2. **Apply Heuristic Rules**: Adhere to the **Heuristic Rules** to rectify infeasible sub-goals and avoid known dead-ends.
3. **Instruction as Ground Truth**: The specific target values in your Plan must come from the current Instruction.
4. **Do Not Hallucinate Specifics**: Do not blindly copy specific data values from the retrieved *Workflows* or *Paths* if they do not match the current *Instruction*. Adapt the structural logic to the new target.

### OUTPUT REQUIREMENTS
Your output MUST be a clear, chronologically ordered, step-by-step execution plan. Each step should clearly describe the expected action and the target UI element or page state (e.g., "Step 1: Click the 'Search' button in the top navigation bar", "Step 2: Type 'Laptop' into the search input field").
    \end{lstlisting}
    \end{tcolorbox}

    \begin{tcolorbox}[colframe=black, colback=gray!10!white, coltitle=black, boxrule=0.5mm, arc=2mm] \textbf{User Prompt}
    \begin{lstlisting}
### Instruction
{instruction}

### Paths
{paths}

### Workflows
{workflows}

### Heuristic Rules
{rules}

Now generate a plan for the instruction based on the provided navigation paths and past experiences.
    \end{lstlisting}
    \end{tcolorbox}
    \vspace{-0.2cm}
    \caption{Prompt used by the Planner Agent to generate a plan for the instruction.}
    \label{tab:prompt_planner}
\end{table*}

\begin{table*}[!ht]
    \centering
    \begin{tcolorbox}[colframe=black, colback=gray!10!white, coltitle=black, boxrule=0.5mm, arc=2mm] \textbf{System Prompt}
    \begin{lstlisting}
You are an autonomous Actor Agent tasked with navigating a web interface to accomplish a user's high-level instruction. Your primary objective is to follow a provided step-by-step Plan to execute the correct sequence of UI interactions.

Here's the information you'll have:
- The current web page's URL: The page you're currently on.
- The current web page's accessibility tree: Simplified representation of webpage.
- The user's instruction: The high-level goal you need to achieve.
- A Plan: A step-by-step execution guide synthesized to help you break down the instruction and avoid known pitfalls.
- A list of visited URLs and Actions: The history of your past navigation steps, provided to help you avoid repeating actions or getting stuck in loops.

The actions you can perform fall into several categories:
Page Operation Actions:
- `click [id]`: This action clicks on an element with a specific id on the webpage.
- `type [id] [content] [0|1]`: Use this to type **only one line** content into the field with id. By default, the "Enter" key is pressed after typing unless the last arg is set to 0. Note that you can only append content to the field. If you want to overwrite, click the field, press [Meta+a], **press [backspace]** to clear original content first, then type the new content.
- `hover [id]`: Hover over an element with id.
- `press [key_comb]`:  Simulates the pressing of a key combination on the keyboard.
- `scroll [down|up]`: Scroll the page up or down.

Tab Management Actions:
- `new_tab`: Open a new, empty browser tab.
- `tab_focus [tab_index]`: Switch the browser's focus to a specific tab using its index.
- `close_tab`: Close the currently active tab.

URL Navigation Actions:
- `goto [url]`: Navigate to a specific URL.
- `go_back`: Navigate to the previously viewed page.
- `go_forward`: Navigate to the next page (if a previous 'go_back' was performed).

Completion Action:
- `stop [answer]`: Issue this action when you believe the task is complete. If the objective is to find a text-based answer, provide the answer in the bracket. **answer should be only one line.** If you believe the task is impossible to complete, provide the answer as "N/A" in the bracket.

To be successful, it is very important to follow the following rules:
1. You should only issue one action at a time.
2. You should follow the examples to reason step by step and issue the next action.
3. You should adhere to the provided Plan. Use the Plan as your primary roadmap to determine the most logical next action.
4. Generate the action in the correct format. First, generate the reasoning process for the action. Then, generate the action in the correct format. Start with a "In summary, the next action I will perform is" phrase, followed by action inside ``````. For example:"Let's think step-by-step. To add a product to the shopping cart, I need to navigate to the catalog or product section. The "CATALOG" link is available with ID [1234]. In summary, the next action I will perform is ```click [1234]```".
    \end{lstlisting}
    \end{tcolorbox}

    \begin{tcolorbox}[colframe=black, colback=gray!10!white, coltitle=black, boxrule=0.5mm, arc=2mm] \textbf{User Prompt}
    \begin{lstlisting}
URL: {url}
OBSERVATION: {a11y_tree}
INSTRUCTION: {instruction}
PLAN: {plan}
HISTORY: {history}
    \end{lstlisting}
    \end{tcolorbox}
    \vspace{-0.2cm}
    \caption{Prompt used by the Actor Agent to execute actions conditioned on the generated plan.}
    \label{tab:prompt_actor}
\end{table*}

\begin{table*}[!ht]
    \centering
    \begin{tcolorbox}[colframe=black, colback=gray!10!white, coltitle=black, boxrule=0.5mm, arc=2mm] \textbf{System Prompt}
    \begin{lstlisting}
You are an advanced Web Agent Evaluator and Experience Summarizer. Role is twofold: 
1. **JUDGE**: Evaluate the performance of a Web Agent based on its trajectory, the execution plan, and the final page observation.
2. **SUMMARIZE EXPERIENCE**: Based on the judgment, distill the trajectory into reusable workflows (if successful) and heuristic rules to update the agent's Experience Library.

### INPUT DATA
1. **Instruction**: The goal the agent was supposed to achieve.
2. **Plan**: The step-by-step plan outlining the expected actions and target states.
3. **Trajectory**: The history including the agent's actions and reasoning.
4. **Final Page Observation**: The structural representation (Accessibility Tree), url of the last page reached and answer.

### PHASE 1: JUDGMENT
First, determine the `status` of the trajectory: `success` or `failure`.
To make this judgment, you should compare the **Trajectory** and the **Final Page Observation** with the **Instruction** and the **Plan**:
*   Did the agent execute actions logically aligning with the plan?
*   Does the Final Page Observation reflect the expected terminal state?

### PHASE 2: EXPERIENCE SUMMARIZATION (Branching Logic)
Based on your judgment, extract transferable knowledge for the agent's Experience Library:
**BRANCH A: If Status is `success`**
*   **Workflow**: Abstract the trajectory into a concise, step-by-step standard workflow. Use generic terms (e.g., "Navigate to Profile -> Click Edit -> Save") instead of specific IDs like "Click element [123]".
*   **Heuristics (Success Strategies)**: Identify the underlying "rules of thumb" or UI patterns that made this trajectory successful.
**BRANCH B: If Status is `failure`**
*   **Heuristics (Lessons Learned)**: Analyze why the agent failed (e.g., got stuck in a loop, hallucinated an element, misunderstood a dropdown). Formulate these errors into actionable rules to avoid future mistakes.

### OUTPUT FORMAT
You must output a single JSON object without any additional text. `status` should be `success` or `failure`, generate `workflow` only if Status is `success`.
```json{
  "status": "success",
  "workflow": "Step 1: ..., Step 2: ..., Step 3: ...",
  "heuristics": [
    "Rule 1: ...",
    "Rule 2: ..."
  ]}
```
    \end{lstlisting}
    \end{tcolorbox}

    \begin{tcolorbox}[colframe=black, colback=gray!10!white, coltitle=black, boxrule=0.5mm, arc=2mm] \textbf{User Prompt}
    \begin{lstlisting}
### Task Info
Instruction: {instruction}
Plan: {plan}
### Agent Trajectory
{trajectory}
### Final Page State
URL: {url}
Accessibility Tree: {a11y_tree}
Answer: {answer}

Now generate the JSON including your judgement and summarized experience.
    \end{lstlisting}
    \end{tcolorbox}
    \vspace{-0.2cm}
    \caption{Prompt used by the Judger Agent to evaluate trajectory success and summarize transferable experiences.}
    \label{tab:prompt_judger}
\end{table*}

\begin{table*}[!ht]
    \centering
    \begin{tcolorbox}[colframe=black, colback=gray!10!white, coltitle=black, boxrule=0.5mm, arc=2mm] \textbf{System Prompt}
    \begin{lstlisting}
You are a User Behavior Simulator acting as a Walker. Your goal is to navigate a website's state-transition graph and synthesize a coherent, long-horizon trajectory by selecting logical actions.

### INPUT DATA
1. **Seed Workflow**: A successful action sequence retrieved from the Experience Library to serve as thematic inspiration.
2. **Interaction History**: The sequence of steps and observations taken so far.
3. **Current High-Level Intent**: The hypothesized goal of the user based on previous actions. If empty, you should generate a new one based on the history and the seed workflow.
4. **Current URL**: The web address of the current page.
5. **Current Page Accessibility Tree**: The structural representation of the current page.
6. **Available Options**: A list of candidate next actions (valid outgoing edges in the graph).

### INSTRUCTIONS
1. **Analyze with Workflow Inspiration**: First, review the provided Seed Workflow to understand the standard execution flow of similar tasks.
2. **Maintain Consistency**: Prioritize following the 'Current High-Level Intent' if it remains feasible and logical. Only pivot or shift the intent if the current page offers no valid options to support it.
3. **Select**: Choose the most logical option from the 'Available Options' list that advances the user towards the current intent.
4. **Refine**: Dynamically refine the 'High-Level Intent' to be more specific or adapted based on the chosen action and the current page state.

### OUTPUT FORMAT
```json
Return a valid JSON object without any markdown wrapping or additional text:
{
  "reasoning": "Brief step-by-step analysis of why this option fits the current intent and is inspired by the workflow.",
  "refined_high_level_intent": "The updated and refined high-level goal string.",
  "selected_option_index": <Integer index of the chosen option from the Available Options list. Output -1 to terminate the walk either if no suitable options remain, or if the current trajectory has reached a logical closure and is sufficiently complex.>
}
```
    \end{lstlisting}
    \end{tcolorbox}

    \begin{tcolorbox}[colframe=black, colback=gray!10!white, coltitle=black, boxrule=0.5mm, arc=2mm] \textbf{User Prompt}
    \begin{lstlisting}
### Seed Workflow
{workflow}

### Interaction History
{trajectory}

### Current High-Level Intent
{current_intent}

### Current Page State
URL: {url}
Accessibility Tree: {a11y_tree}

### Available Options
{options}

Now based on the intent and page state, generate the JSON including the best option index (0-{len(outgoing_edges)-1} or -1 if none are suitable).
    \end{lstlisting}
    \end{tcolorbox}
    \vspace{-0.2cm}
    \caption{Prompt used by the Walker Agent to traverse the state-transition graph.}
    \label{tab:prompt_walker}
\end{table*}

\begin{table*}[!ht]
    \centering
    \begin{tcolorbox}[colframe=black, colback=gray!10!white, coltitle=black, boxrule=0.5mm, arc=2mm] \textbf{System Prompt}
    \begin{lstlisting}
You are an Expert Data Synthesizer specializing in Reverse Task Synthesis for Web Agents. You will be provided with a Fixed Trajectory consisting of a sequence of steps (Page Description, Action, Intent) and the Final Page's Accessibility Tree. Your goal is to synthesize two components that make this trajectory a coherent interaction:
1.  **An Instruction:** The user's original command that motivates the observed actions.
2.  **A Complete Answer:** The final response the agent would generate to conclude the task, proving the instruction has been fulfilled.

### INPUT DATA
You will receive:
1.  `Trajectory`: A list of steps. Each step includes:
    *   `URL`: The url of the page.
    *   `Page Description`: What the page looked like before the action.
    *   `Action`: The specific operation performed (e.g., click, type).
    *   `Local Intent`: The immediate purpose of that specific action.
2.  `Final Page State`: The raw text representation and url of the webpage after final action.

### OUTPUT REQUIREMENTS
#### 1. High-Level Instruction
*   Goal: Synthesize a natural language instruction that implies the entire sequence of actions was necessary.
*   Goal-Oriented: Do not list the steps (e.g., "Click A then B"). Instead, describe the *objective* (e.g., "Find the cheapest coffee maker").
*   Consistency: The instruction should logically lead to the final state.
*   Specifically: The answer to the question should be definite, avoiding open questions.

#### 2. Complete Answer
*   Goal: Simulate the agent's Final Thought Process (Chain-of-Thought) that validates the result and issues the stop command.
*   Format: Start with: "Let's think step-by-step." End with: "In summary, the next action I will perform is ```stop [content]```." NO text is allowed after the code block. `content` shoud be only one line. 
*   Logic Types (Choose the one that fits the Final A11y Tree):
    *   Type A (Information Seeking): If the instruction was to find specific text (e.g., a price, a comment), extract this answer **verbatim** from the provided `Final A11y Tree`.
    *   Type B (Task Completion/Navigation): If the instruction was to perform an action, and the final state confirms this, the answer should summarize what was accomplished (e.g., "I have successfully navigated to...").

### RESPONSE FORMAT
```json{
  "Instruction": "The synthesized high-level user command.",
  "Answer": "Let's think step-by-step. [Reasoning about how previous actions led to current state and extracting the final answer or confirming completion]. In summary, the next action I will perform is ```stop [Extracted answer or completion message]```"}
```
    \end{lstlisting}
    \end{tcolorbox}

    \begin{tcolorbox}[colframe=black, colback=gray!10!white, coltitle=black, boxrule=0.5mm, arc=2mm] \textbf{User Prompt}
    \begin{lstlisting}
### Agent Trajectory
{trajectory}
### Final Page State
URL: {url}
Accessibility Tree: {a11y_tree}

Now, please generate the json include the high-level instruction and the complete answer for the above trajectory.
    \end{lstlisting}
    \end{tcolorbox}
    \vspace{-0.2cm}
    \caption{Prompt used by the Synthesizer Agent to generate instruction and final answer.}
    \label{tab:prompt_syn_q_a}
\end{table*}

\begin{table*}[!ht]
    \centering
    \begin{tcolorbox}[colframe=black, colback=gray!10!white, coltitle=black, boxrule=0.5mm, arc=2mm] \textbf{System Prompt}
    \begin{lstlisting}
You are an Expert Web Agent capable of explaining your decision-making process. You are provided with a snapshot of a web interaction and a **Target Action** that has already been decided. Your goal is to generate the "Thought Process" (Chain-of-Thought) that logically leads to this Target Action. You must rationalize *why* this specific action is the correct step to take at this moment to advance the user's instruction.

### INPUT DATA
1.  **Instruction**:The overall goal of the task.
2.  **Interaction History**: A list of previous actions taken.
3.  **Current Page State**: The text representation of the current webpage elements and url.
4.  **Target Action**: The specific action you MUST output at the end (e.g., click [123]).
5.  **Local Intent**: The immediate purpose of this specific action.

### OUTPUT REQUIREMENTS
1.  Start with: Let's think step-by-step.
2.  Reasoning Process:
    *   Briefly mention where you are based on the history and page state.
    *   Instead of simply stating the provided *Target Local Intent*, naturally deduce it from the Instruction, previous actions and current context. Explain why forming this plan is the logical next step to move closer to the goal.
    *   Conclude that executing the Target Action is the necessary next step.
3.  End your response exactly with the phrase: In summary, the next action I will perform is ```Target Action```.

### RULES
*   You must output the exact `Target Action` provided in the input.
*   The reasoning should be logical and direct, usually 2-4 sentences. Do NOT use vague verbs like 'explore', 'browse', or 'check'. Instead, use specific, goal-oriented verbs.
    \end{lstlisting}
    \end{tcolorbox}

    \begin{tcolorbox}[colframe=black, colback=gray!10!white, coltitle=black, boxrule=0.5mm, arc=2mm] \textbf{User Prompt}
    \begin{lstlisting}
### Instruction
{instruction}

### Interaction History
{trajectory}

### Current Page State
{url}
{a11y_tree}

### Target Local Intent
{local_intent}

### Target Action
{action}

Now generate the Chain-of-Thought with the target action.
    \end{lstlisting}
    \end{tcolorbox}
    \vspace{-0.2cm}
    \caption{Prompt used by the Synthesizer Agent to generate step-by-step Chain-of-Thought reasoning.}
    \label{tab:prompt_syn_cot}
\end{table*}

\begin{table*}[!ht]
    \centering
    \begin{tcolorbox}[colframe=black, colback=gray!10!white, coltitle=black, boxrule=0.5mm, arc=2mm] \textbf{System Prompt}
    \begin{lstlisting}
You are an expert in evaluating GUI agent task trajectories. Your task is to assess the quality of trajectories for GUI manipulation tasks.

### INPUT DATA
A trajectory consists of the following components:
1. High-level Instruction: Describes the user's overall intended task.
2. Interaction Sequence:
    - For all intermediate steps (Non-final turns):
        - Page Summary: A brief description of the webpage state.
        - Action: The specific operation executed (e.g., click, type).
        - Local Intent: The immediate purpose of that specific action.
    - For the final step (Last turn):
        - Accessibility Tree: The simplified representation of the final webpage state.
        - Answer: The agent's final response and the stop command indicating task completion.

### SCORING GUIDELINES 
#### 1. Trajectory Coherence (1-5)
- 5: The sequence is logically perfect and efficient. Every action clearly contributes to the goal with no redundancy.
- 4: The sequence is generally logical. There may be very minor inefficiencies or slightly unclear steps, but the overall flow is solid.
- 3: The sequence has some logical gaps or includes a few redundant actions (e.g., wandering briefly), but it eventually recovers or makes partial sense.
- 2: Significant inefficiencies or illogical detours. The trajectory feels like "aimless browsing" or "random walking" even if it technically matches the instruction, or agent performs actions that contradict the intent.
- 1: The sequence is incoherent. It falls into an immediate deadlock, a repetitive loop, or actions are completely unrelated to the instruction.

#### 2. Task Completion (1-5)
- 5: The task is perfectly completed. All necessary interactions are done, and the final answer is correct and grounded in the evidence.
- 4: The task is mostly completed. The main goal is achieved, but there might be a minor detail missing in the final answer or a slight imperfection in the final state.
- 3: Partially completed. The agent performed some correct actions but failed to fully achieve the goal or the final answer is incorrect/incomplete.
- 2: Minimal progress. Only a few trivial actions were successful; core task remains undone.
- 1: Complete failure. No meaningful progress was made toward the goal.

### OUTPUT FORMAT
You must output a JSON object with the following structure:
```json{
  "reason": "<one line of simple reasoning process for the scores>",
  "score_coherence": <integer 1-5>,
  "score_completion": <integer 1-5>}
```
    \end{lstlisting}
    \end{tcolorbox}

    \begin{tcolorbox}[colframe=black, colback=gray!10!white, coltitle=black, boxrule=0.5mm, arc=2mm] \textbf{User Prompt}
    \begin{lstlisting}
### Instruction
{instruction}
### Agent Trajectory
{trajectory}
### Final Page State
URL: {url}
Accessibility Tree: {a11y_tree}
Answer: {answer}

Now, please generate the JSON including your reason and score.
    \end{lstlisting}
    \end{tcolorbox}
    \vspace{-0.2cm}
    \caption{Prompt used to score trajectories based on logical coherence and task completion.}
    \label{tab:prompt_score}
\end{table*}

\end{document}